\pdfoutput=1
\documentclass{article} %
\usepackage{iclr2027_conference,times}

\usepackage[T1]{fontenc}
\usepackage{hyperref}
\usepackage{url}

\usepackage{graphicx}
\usepackage{booktabs}
\usepackage{multirow}
\usepackage{xspace}

\usepackage{amsmath}
\usepackage{amssymb}

\usepackage{tabularx}
\usepackage{threeparttable}
\usepackage{mathtools}

\usepackage{algorithm}
\usepackage{algorithmic}

\usepackage{pifont}
\usepackage{xcolor}
\usepackage{enumitem}
\usepackage{subcaption}
\usepackage{wrapfig}
\usepackage{placeins}  %
\hypersetup{colorlinks=true, linkcolor=blue, citecolor=blue, urlcolor=blue}

\newcommand{\method}{\textsc{VEIL}\xspace}{}
\newcommand{\codeurl}{\url{https://github.com/ryliu68/VEAL}}

\newcommand{\graytext}[1]{{\color{black!60}#1}}

\title{\method: Visual-State Early-Anchor  Stabilization for Identity Leakage Suppression}

\author{Renyang Liu$^{1}$, Jinyu Cai$^{1,\ast}$, Xinwei Zhang$^{2}$, Linyan Dai$^{2}$,\\
\textbf{Kwok-Yan Lam$^{3}$, Tianwei Zhang$^{3}$, See-Kiong Ng$^{1}$}\\
{\normalfont $^{1}$Institute of Data Science, National University of Singapore}\\
{\normalfont $^{2}$Department of Electrical and Electronic Engineering, The Hong Kong Polytechnic University}\\
{\normalfont $^{3}$College of Computing and Data Science, Nanyang Technological University}\\
{\normalfont $^{\ast}$Corresponding author: \texttt{jinyucai@nus.edu.sg}}}

\iclrfinalcopy
\begin{document}
\maketitle

\begin{abstract}
Text-to-image personalization can bind a subject's visual identity to an identifier using only a few reference images, enabling unauthorized synthesis from publicly shared face photos.
User-side defenses perturb images before release to impair downstream identity recovery while preserving visual quality.
However, existing methods typically optimize denoising or cross-attention signals without jointly controlling the diffusion states used for supervision and the conditioning positions and image regions targeted during optimization.
In this paper, we propose \method (\textbf{V}isual-state \textbf{E}arly-anchor \textbf{I}dentity \textbf{L}eakage suppression), a user-side defense that stabilizes perturbation optimization using fixed ultra-early denoising anchors and posterior-mean latent encoding.
It further targets conditioning positions and image regions that contribute most to the protection objective through attribution-guided selection, saliency-weighted updates, and soft shrinkage.
Under DreamBooth on CelebA-HQ and VGGFace2, \method achieves the highest SSIM and PSNR among the compared defenses on both datasets, with an SSIM of $0.94$ and PSNRs of $37.94$ and $38.21$ dB.
Across the four primary dataset--prompt settings, \method achieves or ties for the highest FDFR, with values ranging from $0.73$ to $0.85$.
Protection also transfers across the evaluated Stable Diffusion variants and personalization procedures without re-optimizing the released images.
Code is available at \codeurl.
\end{abstract}

\section{Introduction}
\label{sec:introduction}

Text-to-image diffusion models support high-fidelity image synthesis and few-shot subject personalization~\citep{cvpr22/SD}.
Methods such as DreamBooth~\citep{cvpr23/Dreambooth}, Textual Inversion~\citep{iclr23/TextualInversion}, Custom Diffusion~\citep{cvpr23/CustomDiffusion}, SVDiff~\citep{iccv23/SVDiff}, and LoRA-based adaptation~\citep{iclr22/LoRa} can associate a subject's visual appearance with an identifier using only a few reference images.
For face identities, publicly available photographs can therefore be used to personalize a generator that synthesizes the depicted individual in novel contexts without consent.

\begin{wrapfigure}[14]{r}{0.50\textwidth}
  \vspace{-20pt}                           %
  \centering
  \includegraphics[width=\linewidth]{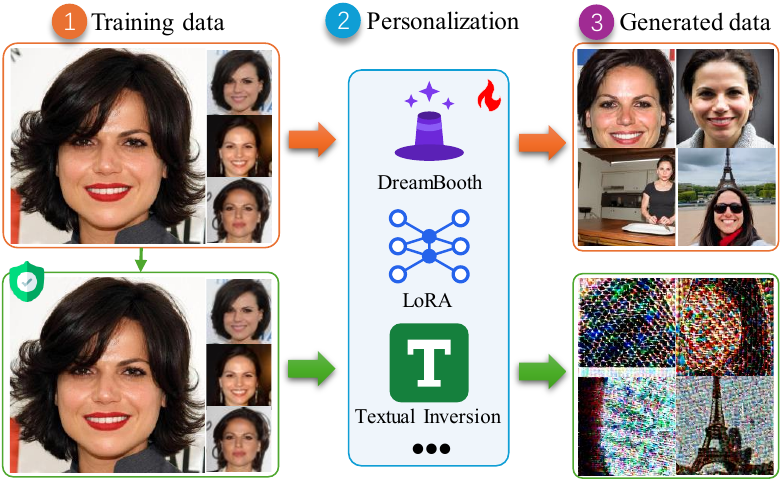}
  \caption{
    User-side protection with \method. Personalization recovers the identity from clean images but not from protected ones.}
  \label{fig:demo_personalization}
\end{wrapfigure}

User-side protection addresses this risk by modifying images before release so that downstream personalization recovers less identity while the released images remain visually faithful, as illustrated in Figure~\ref{fig:demo_personalization}.
Existing defenses construct bounded perturbations by optimizing diffusion training or personalization objectives~\citep{iccv23/Anti-DB,iclr24/SDS,cvpr24/SimAC}. 
Attention-based defenses augment the diffusion training objective with an additional attention-suppression loss to disrupt subject-condition association~\citep{cvpr24/CAAT,mm24/DisDiff,aaai25/Anti-Diffusion}, while fidelity-oriented approaches improve the visual quality of protected images~\citep{aaai25/MYOPIA,aaai26/VCPro}.
These directions improve different aspects of protection, but strong post-personalization suppression and high released-image fidelity remain difficult to achieve simultaneously.
This trade-off is shaped not only by the objective being optimized, but also by how the resulting gradient is generated and applied during protection optimization.
Three choices are particularly consequential: which diffusion states provide supervision, which conditioning positions are suppressed, and which image regions receive perturbation updates.
Temporally, random timestep sampling changes the supervised noise regime across iterations, while adaptive selection may also vary the selected timesteps as the protected image evolves~\citep{cvpr24/SimAC}.
Because different timesteps induce different noise levels, latent structures, and denoising signals, successive updates may be computed from inconsistent visual states (Appendix~\ref{app:detailed_ablation}, Figure~\ref{fig:loss_stability}).
Along the conditioning dimension, existing attention-based defenses generally suppress broad attention maps or target a predefined identifier position~\citep{mm24/DisDiff,aaai25/Anti-Diffusion}.
Broad suppression ignores differences in how conditioning positions contribute to the protection objective, whereas fixed-position targeting assumes that a predefined position consistently captures the relevant interaction.
In image space, conventional sign-based updates discard relative gradient magnitudes and spread perturbations across broad regions, including pixels with limited contribution to the current objective.
Under a fixed perturbation budget, these choices can devote part of the available update to temporally inconsistent or low-contribution components, intensifying the trade-off between protection and fidelity.

To address the above limitations, we propose \method (\textbf{V}isual-state \textbf{E}arly-anchor \textbf{I}dentity \textbf{L}eakage suppression), a user-side defense for high-fidelity face identity protection.
\method first stabilizes denoising supervision using a compact, fixed set of ultra-early denoising anchors together with posterior-mean latent encoding.
Throughout, \emph{ultra-early} refers to the smallest diffusion timesteps, that is, the low-noise end of the schedule.
The fixed anchors retain substantial source-image structure and provide consistent low-noise states across iterations, while averaging their gradients avoids dependence on a single timestep.
Posterior-mean encoding further removes the variability introduced by VAE posterior sampling.
Using this stabilized denoising objective, \method estimates the first-order contribution of each conditioning position and selects the highest-contribution positions for cross-attention suppression.
The selected positions are recomputed as the protected image evolves, allowing the attention objective to follow the current protection state rather than a predefined identifier position.
Saliency weighting and soft shrinkage convert this gradient into a spatially selective perturbation by attenuating low-magnitude updates and removing small accumulated components.
The surrogate denoiser is periodically adapted to the evolving protected images so that subsequent perturbation updates are computed against its response to the current samples.

We evaluate \method on CelebA-HQ~\citep{iclr_18/CelebA-HQ} and VGGFace2~\citep{FG18/VGGFace2}, where it attains the highest SSIM ($0.94$) and PSNR ($37.94$ and $38.21$ dB) among the compared defenses and achieves or ties for the highest FDFR ($0.73$ to $0.85$) in all four primary dataset--prompt settings.
The same protected images remain effective across the evaluated Stable Diffusion variants and personalization procedures without re-optimization.
Our contributions are summarized as follows:
\begin{itemize}[leftmargin=*]
\item We identify temporal consistency, conditioning-position selectivity, and spatial update selectivity as three factors that shape the protection-fidelity trade-off under a bounded perturbation budget.

\item We propose \method, which addresses the three factors through fixed ultra-early anchors with posterior-mean encoding, attribution-guided conditioning-position selection, and saliency-weighted updates with soft shrinkage.

\item Experiments across datasets, personalization procedures, model variants, identifier bindings, and image transformations show that \method combines high released-image fidelity with effective identity suppression and transfers without re-optimization.
\end{itemize}

\section{Related Work}
\label{sec:related_work}

\subsection{Personalized Text-to-Image Diffusion}
\label{sec:related_personalization}

Personalized text-to-image diffusion adapts a pretrained generative model to a target subject from a small set of reference images.
Textual Inversion learns a subject-specific token embedding while keeping the generative model frozen~\citep{iclr23/TextualInversion}.
DreamBooth instead fine-tunes the denoising network to associate a rare identifier with the target subject~\citep{cvpr23/Dreambooth}.
Custom Diffusion~\citep{cvpr23/CustomDiffusion} and SVDiff~\citep{iccv23/SVDiff} restrict adaptation to attention-related or compact parameter subspaces, whereas LoRA-based personalization uses low-rank parameter updates~\citep{iclr22/LoRa}.
Although these methods adapt different parameter subsets, they all enable a subject's visual identity to be reproduced from only a few reference images.
When such images are collected and used without consent, the same capability can enable unauthorized identity synthesis across novel contexts, motivating user-side protection before release.

\subsection{Protection Against Personalization}
\label{sec:related_antipersonalization}

User-side protection modifies images before publication to reduce their utility for unauthorized downstream personalization~\citep{iccv23/Anti-DB,arXiv_26/IDDM}.
For instance, Glaze~\citep{uss23/Glaze} cloaks artistic styles against unauthorized imitation. AdvDM~\citep{icml23/AdvDM} maximizes the diffusion training loss. Mist~\citep{arXiv23/MIST} combines semantic and textural objectives. PhotoGuard~\citep{icml23/PhotoGuard} disrupts generative image editing through encoder- or diffusion-level representations. These methods establish the general setting of pre-release generative protection but are not designed specifically to prevent identity recovery through few-shot face personalization.

Face anti-personalization defenses can be organized by the training signal they intervene on and the fidelity constraints imposed on released images.
Denoising-oriented methods include Anti-DreamBooth~\citep{iccv23/Anti-DB} that perturbs the denoising supervision used by DreamBooth-style fine-tuning, SDS-based protection~\citep{iclr24/SDS} that adapts score-distillation objectives, and SimAC~\citep{cvpr24/SimAC} that further introduces adaptive timestep selection to emphasize influential diffusion states. Attention-based defenses instead intervene in subject-condition association: Anti-Diffusion~\citep{aaai25/Anti-Diffusion} suppresses broad cross-attention responses, DisDiff~\citep{mm24/DisDiff} targets a predefined identifier position such as \texttt{sks}, and CAAT~\citep{cvpr24/CAAT} disrupts attention-mediated concept association. 
Fidelity-oriented methods, including MYOPIA~\citep{aaai25/MYOPIA}, VCPro~\citep{aaai26/VCPro}, and UEMask~\citep{neucom26/UEMask}, improve the visual quality of protected images by reducing perceptible distortion, as does InMark~\citep{cvpr24/InMark} by concentrating protection on influential pixels.
Other defenses address attacker-side variability: MetaCloak~\citep{cvpr24/MetaCloak} uses meta-learning, PAP~\citep{neurips24/PAP} removes the dependence on the inference prompt, and AntiPure~\citep{iccv25/AntiPure} targets purification-resistant perturbations.

Across the defenses above, the gradient signal that drives the perturbation remains unstable and diffuse: supervision is drawn from timesteps that change across iterations, conditioning positions are either all suppressed or fixed in advance, and the spatial update is typically spread uniformly under a sign-based rule.
As a result, part of the budget is spent on updates that are temporally inconsistent or weakly related to the objective.
\method treats this as one problem, first stabilizing the gradient signal with fixed ultra-early anchors and posterior-mean encoding and then concentrating it through attribution-guided conditioning-position selection and saliency-weighted shrinkage updates.

\section{Preliminaries and Problem Formulation}
\label{sec:problem}

\subsection{Latent Diffusion and Personalization}
\label{sec:prelim_diffusion}

We consider a pretrained latent diffusion model with a VAE encoder $\mathcal{E}_{\phi}$ and a conditional denoising network $f_{\theta_0}$.
Let $\mathcal{X}=[-1,1]^{H\times W\times C}$ denote the normalized image space.
For $x\in\mathcal{X}$, the encoder parameterizes a latent posterior $q_{\phi}(z_0\mid x)$, and the forward diffusion process constructs
\begin{equation}
z_t
=
\sqrt{\bar{\alpha}_t}\,z_0
+
\sqrt{1-\bar{\alpha}_t}\,\varepsilon,
\quad
z_0\sim q_{\phi}(\cdot\mid x),
\quad
\varepsilon\sim\mathcal{N}(0,I),
\label{eq:forward_diffusion}
\end{equation}
where $t\in\{0,\ldots,T-1\}$ and $\bar{\alpha}_t$ is determined by the noise schedule.
Under text condition $c$, the denoising network is trained with
\begin{equation}
\mathcal{L}_{\mathrm{diff}}(\theta)
=
\mathbb{E}_{x,z_0,t,\varepsilon,c}
\left[
\left\|
f_{\theta}(z_t,t,c)-y_t
\right\|_2^2
\right],
\label{eq:diffusion_training}
\end{equation}
where $y_t$ is the target determined by the model prediction parameterization.

Let $\mathcal{D}=\{x_i\}_{i=1}^{n}$ denote a reference set depicting a target identity, and let $c_{\mathrm{id}}$ contain a subject identifier.
A personalization algorithm $\mathcal{A}$ produces
\begin{equation}
\theta_{\mathcal{D}}
=
\mathcal{A}
\big(
\theta_0,
\mathcal{D},
c_{\mathrm{id}}
\big),
\label{eq:personalization}
\end{equation}
where $\theta_{\mathcal{D}}$ may include fully fine-tuned weights, parameter-efficient adapters, or learned token embeddings.
Given an inference prompt $p$, the personalized generator samples $\hat{x}\sim G_{\theta_{\mathcal{D}}}(\cdot\mid p)$.
We use $S_{\mathrm{id}}(\hat{x},\mathcal{D})$ to denote an identity-recovery score, with larger values indicating stronger recovery of the identity represented by $\mathcal{D}$.

\subsection{Threat Model}
\label{sec:threat_model}

\noindent\textbf{Attacker.}
The attacker collects publicly released face images and uses a personalization algorithm, as defined in Eq.~\eqref{eq:personalization}, to adapt a text-to-image diffusion model.
The attacker controls the personalization procedure, training configuration, subject identifier, and inference prompts.
We consider an oblivious attacker who applies an existing personalization procedure to the released images without tailoring it to the protection mechanism.
We instantiate the attacker with Stable Diffusion U-Net backbones and allow it to apply standard preprocessing or purification to the released images before personalization.

\noindent\textbf{Defender.}
The defender can modify only the images before release and has no access to the attacker's subsequent personalization process or adapted model.
The defender has white-box access only to a surrogate model, which need not match the attacker's model or personalization setup.

\subsection{Problem Formulation}
\label{sec:protected_objective}

The feasible protected reference sets are
\begin{equation}
\mathcal{B}_{\epsilon}(\mathcal{D})
=
\Bigl\{
\tilde{\mathcal{D}}=\{\tilde{x}_i\}_{i=1}^{n}
\;\Bigm|\;
\tilde{x}_i=\Pi_{\mathcal{X}}(x_i+\delta_i),\
\|\delta_i\|_{\infty}\leq\epsilon,\ \forall i
\Bigr\},
\label{eq:protection_set}
\end{equation}
where $\Pi_{\mathcal{X}}$ projects onto the valid image space.
The attacker personalizes on $\tilde{\mathcal{D}}\in\mathcal{B}_{\epsilon}(\mathcal{D})$:
\begin{equation}
\theta_{\tilde{\mathcal{D}}}
=
\mathcal{A}
\big(
\theta_0,
\tilde{\mathcal{D}},
c_{\mathrm{id}}
\big).
\label{eq:protected_personalization}
\end{equation}

For a fixed attacker configuration, let $\mathcal{P}$ denote the distribution over inference prompts.
The ideal protection objective is
\begin{equation}
\tilde{\mathcal{D}}^{*}
=
\arg\min_{
\tilde{\mathcal{D}}
\in
\mathcal{B}_{\epsilon}(\mathcal{D})
}
\;
\mathbb{E}_{\substack{
p\sim\mathcal{P},\\
\hat{x}\sim
G_{\theta_{\tilde{\mathcal{D}}}}(\cdot\mid p)
}}
\left[
S_{\mathrm{id}}
\big(
\hat{x},
\mathcal{D}
\big)
\right].
\label{eq:ideal_protection}
\end{equation}

Direct optimization of Eq.~\eqref{eq:ideal_protection} requires differentiating through the attacker's personalization and generation processes.
We therefore optimize a pre-personalization proxy based on the surrogate denoising objective, which is directly coupled to the training signal used during downstream personalization.
To make this proxy reliable under a bounded budget, \method stabilizes its temporal support and selectively applies the gradient across conditioning positions and image regions.

\section{Method}
\label{sec:method}

\subsection{Overview}
\label{sec:method_overview}

\begin{figure*}[!ht]
\centering
\includegraphics[width=\textwidth]{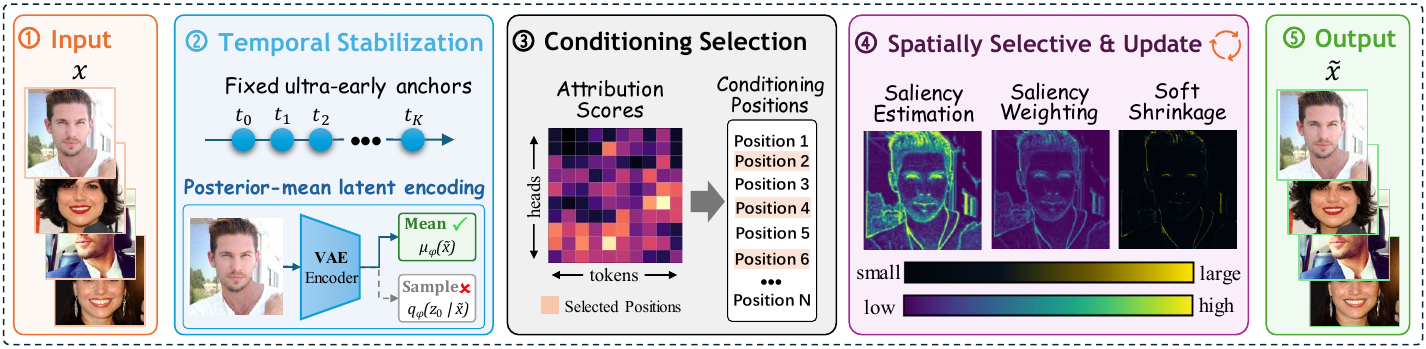}
\caption{
Overview of \method.
The framework comprises temporal stabilization (\ding{173}), attribution-guided conditioning-position selection (\ding{174}), and a spatially selective perturbation update (\ding{175}).
}
\label{fig:framework}
\end{figure*}

As illustrated in Figure~\ref{fig:framework}, \method organizes protection optimization into three coupled stages.
Fixed ultra-early anchors and posterior-mean latent encoding first provide consistent denoising supervision across perturbation iterations (\ding{173}).
This stabilized objective supplies the attribution signal used to identify the conditioning positions that contribute most strongly to denoising disruption, and the selected positions are further suppressed through the cross-attention loss (\ding{174}).
The denoising and attention objectives are then combined across anchors to form the joint protection gradient.
Finally, saliency weighting and soft shrinkage convert this gradient into a spatially selective perturbation that prioritizes high-contribution regions while removing small accumulated components (\ding{175}).

\subsection{Temporal Stabilization}
\label{sec:early_anchor_disruption}

\paragraph{Fixed ultra-early anchors.}
We use \emph{anchor} to denote a diffusion timestep at which the denoising objective is evaluated during perturbation optimization.
The noise level, latent structure, and denoising signal vary across diffusion timesteps, making the perturbation gradient timestep-dependent.
Changing the supervised timestep across iterations therefore changes the diffusion state from which each update is computed.
Let $\mathcal{T}\subset\{0,\ldots,T-1\}$ denote the fixed set of ultra-early denoising anchors, taken from the smallest timesteps of the schedule.
At these low-noise states, the noisy latent retains substantial input-specific structure.
They are also the states at which identity is resolved: denoising recovers identity-irrelevant content at high noise levels and restores identity-relevant detail at low noise levels~\citep{iclr25/UIFace}.
Reusing the same anchor set across iterations maintains consistent temporal support, while averaging across anchors reduces dependence on any single timestep.

\paragraph{Posterior-mean encoding.}
Sampling from the VAE posterior introduces gradient variability in addition to the diffusion noise.
During perturbation optimization, \method uses the posterior mean:
\begin{equation}
\tilde{z}_0
=
\mu_{\phi}(\tilde{x}),
\label{eq:vae_mean}
\end{equation}
where $\mu_{\phi}(\tilde{x})$ is the mean of $q_{\phi}(z_0\mid\tilde{x})$.
For each $t\in\mathcal{T}$, we sample a fresh $\varepsilon\sim\mathcal{N}(0,I)$ and form
\begin{equation}
\tilde{z}_t
=
\sqrt{\bar{\alpha}_t}\,\tilde{z}_0
+
\sqrt{1-\bar{\alpha}_t}\,\varepsilon.
\label{eq:protected_noisy_latent}
\end{equation}

The fixed anchors and posterior-mean encoding remove distinct sources of variation in the protection gradient.
The anchors keep the supervised diffusion states unchanged across iterations, whereas posterior-mean encoding fixes the latent representation before diffusion noise is added.
Their combination makes successive updates more comparable while retaining multi-timestep supervision.

\paragraph{Denoising disruption.}
Let $f_{\theta_s}$ denote the surrogate denoiser, and let $c_{\mathrm{sur}}$ denote the empty-prompt embedding used as a fixed surrogate condition.
The denoising-disruption loss at anchor $t$ is
\begin{equation}
\mathcal{L}_{\mathrm{denoise}}(t)
=
\mathbb{E}_{\varepsilon}
\left[
\left\|
f_{\theta_s}
\big(
\tilde{z}_t,t,c_{\mathrm{sur}}
\big)
-
y_t
\right\|_2^2
\right],
\label{eq:denoise_disruption}
\end{equation}
where $y_t$ is the target determined by the diffusion prediction parameterization.
At each perturbation iteration, the expectation is estimated using one fresh noise draw per anchor.
\method maximizes $\mathcal{L}_{\mathrm{denoise}}(t)$ with respect to the protected image, thereby increasing the surrogate denoising error induced by that image.

\subsection{Conditioning-Position Selection}
\label{sec:conditioning_selection}

Although $c_{\mathrm{sur}}$ is obtained from the empty prompt, its encoded sequence contains $N$ conditioning positions and produces nonuniform cross-attention responses.
These positions contribute differently to the denoising-disruption objective.
\method therefore scores each position by the absolute value of its first-order contribution and selects the highest-scoring positions for cross-attention suppression.

Let $A^{(\ell,h)}(t)\in\mathbb{R}^{U\times N}$ denote a cross-attention map at anchor $t$, where $\ell$ and $h$ index the attention layer and head, respectively, and $U$ is the number of spatial positions at the selected attention resolution.
Let $\mathcal{J}$ denote the layer--head pairs used for attribution.
For conditioning position $i$, we define
\begin{equation}
s_i(t)
=
\frac{1}{|\mathcal{J}|U}
\sum_{(\ell,h)\in\mathcal{J}}
\sum_{u=1}^{U}
\left|
A^{(\ell,h)}_{u,i}(t)
\frac{
\partial\mathcal{L}_{\mathrm{denoise}}(t)
}{
\partial A^{(\ell,h)}_{u,i}(t)
}
\right|.
\label{eq:conditioning_score}
\end{equation}
This gradient-times-activation score estimates the local first-order contribution of each conditioning position to the denoising-disruption objective in absolute magnitude~\citep{NeurIPS_25/CAD}.
Using the denoising objective for attribution keeps conditioning-position selection aligned with the current protection signal rather than with a predefined identifier position.

Let $k=\max(1,\lfloor\rho N\rfloor)$, where $\rho\in(0,1]$ is the selection ratio.
The corresponding binary mask is
\begin{equation}
M_{\mathrm{cond},i}(t)
=
\mathbb{I}
\left[
i\in
\operatorname{Top}_{k}
\left(
\{s_j(t)\}_{j=1}^{N}
\right)
\right].
\label{eq:conditioning_mask}
\end{equation}
The attribution scores and mask are recomputed from the current protected image and detached before evaluating the perturbation gradient, so no gradient is propagated through the top-$k$ selection.

We aggregate the cross-attention maps over $\mathcal{J}$ and bound their values as
\begin{equation}
\bar{A}(t)
=
\operatorname{clip}
\left(
\frac{\kappa}{|\mathcal{J}|}
\sum_{(\ell,h)\in\mathcal{J}}
A^{(\ell,h)}(t),
0,1
\right),
\label{eq:aggregated_attention}
\end{equation}
where $\kappa>0$ is a fixed scaling factor.
The clip bounds the contribution of each response so that a few strong activations cannot dominate the loss.
The attribution-guided attention loss is
\begin{equation}
\mathcal{L}_{\mathrm{attn}}(t)
=
-
\frac{
\left\|
\bar{A}(t)
\odot
M_{\mathrm{cond}}(t)
\right\|_F^2
}{
\max\!\left(
U\left\|M_{\mathrm{cond}}(t)\right\|_1,
1
\right)
}.
\label{eq:attn_loss}
\end{equation}
Here, $M_{\mathrm{cond}}(t)$ is broadcast over spatial positions.
Because $\mathcal{L}_{\mathrm{attn}}(t)\leq 0$, maximizing it drives the cross-attention energy at the selected conditioning positions toward zero.

\subsection{Joint Protection Objective}
\label{sec:joint_objective}

The complete protection objective combines denoising disruption and attribution-guided attention suppression across the fixed anchor set:
\begin{equation}
\mathcal{L}_{\mathrm{VEIL}}
=
\frac{1}{|\mathcal{T}|}
\sum_{t\in\mathcal{T}}
\left[
\mathcal{L}_{\mathrm{denoise}}(t)
+
\lambda_{\mathrm{attn}}
\mathcal{L}_{\mathrm{attn}}(t)
\right],
\label{eq:final_objective}
\end{equation}
where $\lambda_{\mathrm{attn}}\geq0$ controls the attention-suppression term.

\subsection{Spatially Selective Update}
\label{sec:soft_sparse_perturbation}

A conventional sign update assigns the same step magnitude to every nonzero gradient component and therefore discards their relative magnitudes.
Under a bounded perturbation budget, this may allocate updates to pixels that contribute little to the joint protection objective.
\method instead derives a spatial weight from the joint gradient and applies soft shrinkage to the accumulated perturbation.

Let $\delta^{(r)}=\tilde{x}^{(r)}-x$ denote the perturbation at iteration $r$, with $\delta^{(0)}=0$.
The gradient of the joint objective and its channel-averaged magnitude are
\begin{equation}
g^{(r)}
=
\nabla_{\delta}
\mathcal{L}_{\mathrm{VEIL}}
\big(
\delta^{(r)}
\big),
\quad
m^{(r)}
=
\operatorname{mean}_{\mathrm{ch}}
\left(
\left|g^{(r)}\right|
\right).
\label{eq:pixel_saliency}
\end{equation}
We convert $m^{(r)}$ into a bounded spatial weight:
\begin{equation}
w^{(r)}
=
\left[
\operatorname{clip}
\left(
\frac{
m^{(r)}
}{
\operatorname{Quantile}
\left(
m^{(r)},q_{\mathrm{sal}}
\right)
+
10^{-12}
},
0,1
\right)
\right]^{\gamma},
\label{eq:sparse_weight}
\end{equation}
where $q_{\mathrm{sal}}\in(0,1)$ is the reference quantile and $\gamma>0$ controls the concentration of the spatial weights. The weight map is broadcast over image channels.

The element-wise soft-shrinkage operator is
\begin{equation}
\operatorname{Shrink}_{\tau}(a)
=
\operatorname{sign}(a)\odot
\max\!\left(|a|-\tau,0\right).
\label{eq:shrinkage_operator}
\end{equation}
The perturbation update is
\begin{equation}
\begin{aligned}
\bar{\delta}^{(r+1)}
&=
\Pi_{[-\epsilon,\epsilon]}
\left(
\operatorname{Shrink}_{\tau}
\left(
\delta^{(r)}
+
\alpha
w^{(r)}
\odot
\operatorname{sign}
\left(
g^{(r)}
\right)
\right)
\right),\\
\tilde{x}^{(r+1)}
&=
\Pi_{\mathcal{X}}
\left(
x+\bar{\delta}^{(r+1)}
\right),
\quad
\delta^{(r+1)}
=
\tilde{x}^{(r+1)}-x,
\end{aligned}
\label{eq:ssp_update}
\end{equation}
where $\alpha$ is the ascent step size and $\tau=\tau_s\epsilon$ is the shrinkage threshold.
Saliency weighting scales the sign update according to the relative spatial gradient magnitude.
Soft shrinkage sets sufficiently small accumulated components to zero and contracts the remaining components without imposing a hard spatial mask.
Together, these operations concentrate the bounded perturbation on spatial components that contribute more strongly to the joint protection objective.

\paragraph{Alternating optimization.}
For each reference image, the surrogate is initialized from the pretrained model as $\theta_s=\theta_0$.
After an initial block of $R$ perturbation iterations, we perform $E$ alternating rounds of surrogate adaptation and perturbation optimization.
In each round, the surrogate is updated for $S$ steps on the current protected image by minimizing Eq.~\eqref{eq:diffusion_training} under $c_{\mathrm{sur}}$, then fixed for the next $R$ perturbation iterations.
Algorithm~\ref{alg:veil} in Appendix~\ref{app:algorithm} provides the complete procedure.

\section{Evaluation}
\label{sec:evaluation}

\subsection{Setup}
\label{sec:setup}

\noindent\textbf{Datasets.}
We evaluate \method on CelebA-HQ~\citep{iclr_18/CelebA-HQ} and VGGFace2~\citep{FG18/VGGFace2} using the identity splits and preprocessing protocol of Anti-DreamBooth~\citep{iccv23/Anti-DB}.
Each dataset contains 50 identities, with four $512\times512$ reference images per identity used for protection and downstream personalization.
The main DreamBooth (DB) evaluations use all 50 identities from each dataset, while the remaining analyses use the first 10 identities from each evaluated dataset.

\noindent\textbf{Baselines.}
We compare \method with Anti-DreamBooth (Anti-DB)~\citep{iccv23/Anti-DB}, score-distillation-based protection (SDS-)~\citep{iclr24/SDS}, VCPro~\citep{aaai26/VCPro}, MYOPIA~\citep{aaai25/MYOPIA}, Anti-Diffusion (Anti-Diff)~\citep{aaai25/Anti-Diffusion}, CAAT~\citep{cvpr24/CAAT}, DisDiff~\citep{mm24/DisDiff}, and SimAC~\citep{cvpr24/SimAC}.
All methods use their official implementations; additive pixel-space methods use an $\ell_{\infty}$ budget of $\epsilon=5\times10^{-2}$ under each implementation's own pixel range (measured norms in Table~\ref{tab:measured_linf}), while MYOPIA (JND-weighted) keeps its EOT-based default of $\epsilon=5\times10^{-1}$.

\noindent\textbf{Evaluation metrics.}
Released-image fidelity is measured by SSIM ($\uparrow$)~\citep{tip04/SSIM}, PSNR ($\uparrow$), and LPIPS ($\downarrow$)~\citep{cvpr18/LPIPS}.
For personalization outputs, FDFR ($\uparrow$) measures the fraction of generated images in which RetinaFace~\citep{cvpr20/RetinaFace} detects no face, ISM ($\downarrow$) measures ArcFace~\citep{cvpr19/ArcFace} similarity to the clean reference identity, SER-FIQ~\citep{cvpr20/SER-FIQ} ($\downarrow$) measures the recognition utility of the generated face, and CLIP-F ($\downarrow$) follows VCPro~\citep{aaai26/VCPro} and scores face quality with CLIP~\citep{icml/clip}.
ISM and SER-FIQ are averaged over the generations in which a face is detected.
Because this average excludes generations without a detected face, we also report the identity-recovery rate, the fraction of all generations in which a face is detected and matched to the reference identity under the ArcFace verification threshold.
Detailed metric definitions and aggregation rules are provided in Appendix~\ref{app:metric_details}.

\noindent\textbf{Implementation details.}
Protected images are generated using Stable Diffusion 2.1-base (SD v2.1)~\citep{cvpr22/SD} with an empty-prompt surrogate and fixed anchors $\mathcal{T}=\{0,25,50,75,100,125\}$.
Protection runs $R=16$ iterations, followed by $E=6$ alternating rounds of surrogate adaptation and protection optimization.
We set $\rho=0.6$, $\lambda_{\mathrm{attn}}=1.75$, and random seed 42.
For downstream evaluation, SD v2.1 is personalized with DreamBooth for $1{,}000$ steps using \textit{``a photo of sks person''}, learning rate $5\times10^{-7}$, and batch size 2.
Each model generates 32 images per identity under P1--P6.
P1 is held out from personalization, P2 matches the training prompt, and P3--P6 introduce contextual variations.
Table~\ref{tab:main_selected_comparison} reports P1 and P2, while Appendix~\ref{app:additional_prompts} reports P3--P6.
In all tables, \textbf{bold} and \underline{underlined} values mark the best and second-best results among the compared methods.
Protection hyperparameters, personalization and generation protocols, and baseline, robustness, and transfer settings are provided in Table~\ref{tab:veil_hyperparameters}, Appendix~\ref{subsec:generation_protocol}, and~\ref{app:baseline_transfer_protocols}, respectively.

\subsection{Main Results}
\label{sec:main_results}

\begin{table*}[!ht]
\centering

\small
\caption{
Released-image fidelity and post-personalization suppression under DreamBooth (P1, P2).
}
\setlength{\tabcolsep}{3pt}
\renewcommand{\arraystretch}{1.05}
\resizebox{\textwidth}{!}{
\begin{tabular}{llccccccccccc}
\toprule
\multirow{2}{*}{Dataset} & \multirow{2}{*}{Method}
& \multicolumn{3}{c}{Protected-image fidelity}
& \multicolumn{4}{c}{Prompt \textbf{P1}}
& \multicolumn{4}{c}{Prompt \textbf{P2}} \\
\cmidrule(lr){3-5}\cmidrule(lr){6-9}\cmidrule(lr){10-13}
&
& SSIM $\uparrow$ & PSNR $\uparrow$ & LPIPS $\downarrow$
& SER-FIQ $\downarrow$ & FDFR $\uparrow$ & ISM $\downarrow$ & CLIP-F $\downarrow$
& SER-FIQ $\downarrow$ & FDFR $\uparrow$ & ISM $\downarrow$ & CLIP-F $\downarrow$ \\
\midrule

\multirow{10}{*}{CelebA-HQ}
& \graytext{ORG} & \graytext{1.00} & \graytext{80.00} & \graytext{0.00} & \graytext{0.73} & \graytext{0.02} & \graytext{0.47} & \graytext{0.34} & \graytext{0.75} & \graytext{0.00} & \graytext{0.71} & \graytext{0.56} \\
& Anti-DB          & 0.90 & 34.34 & 0.20 & 0.40 & 0.45 & 0.24 & 0.26 & 0.31 & 0.40 & 0.35 & 0.39 \\
& SDS-             & 0.74 & 29.81 & 0.30 & 0.77 & 0.00 & 0.52 & 0.35 & 0.76 & 0.00 & 0.62 & 0.49 \\
& VCPro            & 0.92 & \underline{37.40} & \underline{0.13} & 0.73 & 0.02 & 0.42 & 0.22 & 0.72 & 0.01 & 0.59 & 0.36 \\
& MYOPIA     & 0.91 & 33.83 & \underline{0.13} & 0.77 & 0.02 & 0.49 & 0.37 & 0.70 & 0.00 & 0.51 & \underline{0.29} \\
& Anti-Diff   & \underline{0.93} & 35.70 & 0.18 & 0.45 & 0.36 & 0.27 & 0.29 & 0.19 & 0.55 & \underline{0.32} & 0.36 \\
& CAAT             & 0.91 & 34.46 & 0.20 & 0.32 & 0.47 & 0.26 & 0.26 & \underline{0.16} & 0.61 & \textbf{0.30} & 0.32 \\
& DisDiff          & 0.92 & 35.04 & 0.15 & \underline{0.22} & \underline{0.79} & 0.21 & \underline{0.18} & 0.20 & \underline{0.82} & 0.34 & 0.34 \\
& SimAC            & 0.92 & 35.03 & 0.15 & \underline{0.22} & \underline{0.79} & \textbf{0.18} & \textbf{0.17} & 0.24 & 0.74 & 0.34 & 0.34 \\
& \method          & \textbf{0.94} & \textbf{37.94} & \textbf{0.12} & \textbf{0.16} & \textbf{0.85} & \underline{0.20} & \underline{0.18} & \textbf{0.15} & \textbf{0.83} & 0.34 & \textbf{0.26} \\

\midrule

\multirow{10}{*}{VGGFace2}
& \graytext{ORG} & \graytext{1.00} & \graytext{80.00} & \graytext{0.00} & \graytext{0.72} & \graytext{0.01} & \graytext{0.49} & \graytext{0.32} & \graytext{0.75} & \graytext{0.01} & \graytext{0.67} & \graytext{0.48} \\
& Anti-DB          & 0.90 & 34.52 & 0.21 & 0.40 & 0.43 & 0.27 & 0.14 & 0.35 & 0.32 & 0.35 & 0.31 \\
& SDS-             & 0.74 & 29.87 & 0.31 & 0.77 & 0.00 & 0.54 & 0.33 & 0.75 & 0.00 & 0.62 & 0.43 \\
& VCPro            & 0.90 & \underline{36.40} & 0.16 & 0.73 & 0.02 & 0.44 & 0.12 & 0.71 & 0.01 & 0.59 & 0.30 \\
& MYOPIA     & \underline{0.92} & 34.35 & \textbf{0.11} & 0.77 & 0.02 & 0.51 & 0.34 & 0.72 & 0.00 & 0.55 & 0.33 \\
& Anti-Diff   & \underline{0.92} & 36.01 & 0.20 & 0.43 & 0.34 & 0.30 & 0.18 & \underline{0.24} & 0.46 & 0.34 & 0.27 \\
& CAAT             & 0.90 & 34.65 & 0.21 & 0.32 & 0.51 & 0.26 & 0.11 & \underline{0.24} & 0.49 & \underline{0.32} & \underline{0.25} \\
& DisDiff          & 0.91 & 35.23 & 0.17 & \underline{0.18} & \underline{0.83} & \underline{0.22} & 0.11 & 0.29 & 0.64 & 0.37 & 0.26 \\
& SimAC            & 0.91 & 35.20 & 0.17 & \textbf{0.17} & \textbf{0.84} & \textbf{0.19} & \textbf{0.09} & 0.26 & \underline{0.67} & 0.38 & 0.26 \\
& \method          & \textbf{0.94} & \textbf{38.21} & \underline{0.14} &  \underline{0.18} & \textbf{0.84} & \underline{0.22} & \underline{0.10} & \textbf{0.22} & \textbf{0.73} & \textbf{0.30} & \textbf{0.16} \\

\bottomrule
\end{tabular}
}

\label{tab:main_selected_comparison}
\end{table*}

\noindent\textbf{Quantitative results.} In Table~\ref{tab:main_selected_comparison}, ORG denotes personalization on unprotected images and serves as the identity-recovery reference.
VCPro and MYOPIA achieve low LPIPS, but their FDFR is at most $0.02$ in all four settings.
SDS- incurs substantially greater released-image distortion while retaining near-zero FDFR.
Anti-DB, Anti-Diff, CAAT, DisDiff, and SimAC achieve stronger suppression, but their released-image fidelity is consistently lower than that of \method. \method obtains the highest SSIM ($0.94$) and PSNR ($37.94$/$38.21$ dB) on both datasets.
Anti-DB, CAAT, DisDiff, and SimAC share the measured $\ell_\infty$ budget of \method (Table~\ref{tab:measured_linf}), so its PSNR gain of about 3~dB over them is obtained under an equal budget.
It also achieves the lowest LPIPS on CelebA-HQ ($0.12$) and the second-lowest LPIPS on VGGFace2 ($0.14$).
For post-personalization suppression, \method achieves or ties for the highest FDFR in all four settings, reaching $0.85$ and $0.83$ on CelebA-HQ, and $0.84$ and $0.73$ on VGGFace2.
It ranks first or second for SER-FIQ and CLIP-F in every setting.
For ISM, \method ranks first or second in three settings, while CAAT is lower on CelebA-HQ under P2 ($0.30$ versus $0.34$).
\method lowers the identity-recovery rate from $0.80$--$0.99$ for ORG to $0.05$--$0.19$, whereas uniform random noise with twice the $\ell_\infty$ budget of \method leaves it at the level of ORG. MTCNN detection with VGG-Face recognition gives the same result (Appendix~\ref{app:recovery}).
\method is the only evaluated defense that attains both the highest SSIM and PSNR and the highest or tied-highest FDFR.
On the 40 identities per dataset not used for hyperparameter selection, \method attains significantly higher SSIM and PSNR than every baseline, with FDFR within $0.08$ of DisDiff and SimAC, and across three DreamBooth seeds it has the highest mean FDFR in all four settings (Appendices~\ref{app:heldout} and~\ref{app:seeds}).

\begin{figure}[t]
\centering
\makebox[0.2\textwidth]{\small ORG}\makebox[0.2\textwidth]{\small Anti-DB}\makebox[0.2\textwidth]{\small SDS-}\makebox[0.2\textwidth]{\small VCPro}\makebox[0.2\textwidth]{\small MYOPIA}\\[1pt]
\includegraphics[width=\textwidth]{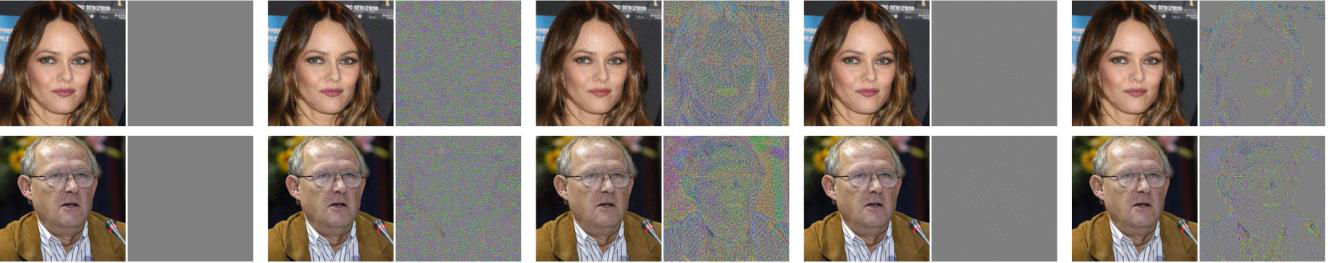}\\[3pt]
\makebox[0.2\textwidth]{\small Anti-Diff}\makebox[0.2\textwidth]{\small CAAT}\makebox[0.2\textwidth]{\small DisDiff}\makebox[0.2\textwidth]{\small SimAC}\makebox[0.2\textwidth]{\small \method}\\[1pt]
\includegraphics[width=\textwidth]{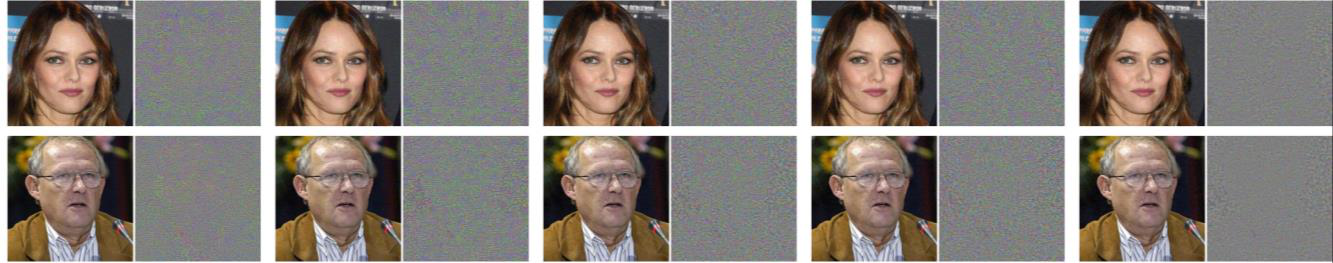}
\caption{Released images and residual perturbations of ORG and all defenses. Within each method, the left column shows the protected image, or the clean image for ORG, and the right column shows the residual magnified five times. The top row is a CelebA-HQ identity and the bottom row is a VGGFace2 identity. More identities are shown in Appendix Figure~\ref{fig:ue_visualization}.}
\label{fig:ue_main}
\end{figure}

\begin{figure}[t]
\centering
\setlength{\tabcolsep}{2pt}
\renewcommand{\arraystretch}{0.5}
\begin{tabular}{rc}
& \makebox[0.0835\textwidth]{\scriptsize ORG}\makebox[0.0835\textwidth]{\scriptsize Anti-DB}\makebox[0.0835\textwidth]{\scriptsize SDS-}\makebox[0.0835\textwidth]{\scriptsize VCPro}\makebox[0.0835\textwidth]{\scriptsize MYOPIA}\makebox[0.0835\textwidth]{\scriptsize Anti-Diff}\makebox[0.0835\textwidth]{\scriptsize CAAT}\makebox[0.0835\textwidth]{\scriptsize DisDiff}\makebox[0.0835\textwidth]{\scriptsize SimAC}\makebox[0.0835\textwidth]{\scriptsize \method} \\
\raisebox{12pt}{\scriptsize CelebA-HQ, P1} & \includegraphics[width=0.85\textwidth]{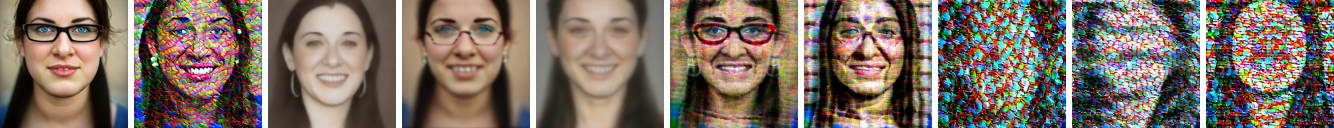} \\
\raisebox{12pt}{\scriptsize CelebA-HQ, P2} & \includegraphics[width=0.85\textwidth]{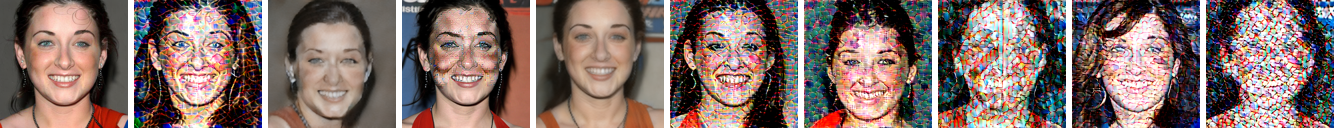} \\
\raisebox{12pt}{\scriptsize VGGFace2, P1} & \includegraphics[width=0.85\textwidth]{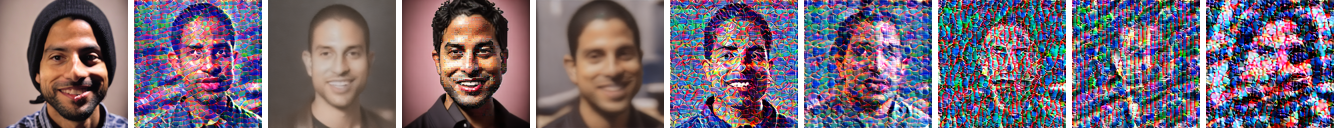} \\
\raisebox{12pt}{\scriptsize VGGFace2, P2} & \includegraphics[width=0.85\textwidth]{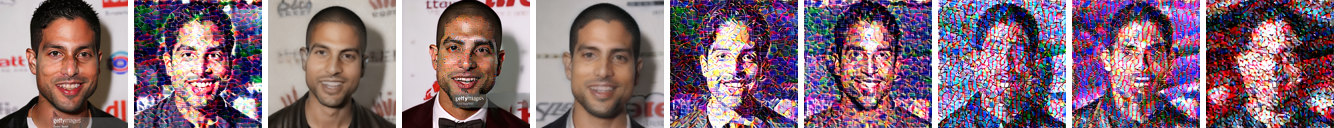} \\
\end{tabular}
\caption{DreamBooth generations after training on the released images of each method, for one identity per dataset under P1 and P2. Generations under P3--P6 are shown in Appendix Figure~\ref{fig:qualitative_examples}.}
\label{fig:gen_main}
\end{figure}

\noindent\textbf{Qualitative results.} Figure~\ref{fig:ue_main} shows the released images of all methods. Among them, VCPro has the closest PSNR to \method, and DisDiff and SimAC share its $\ell_\infty$ budget. At this budget, the residual of \method is visibly weaker than those of DisDiff and SimAC. Figure~\ref{fig:gen_main} shows the resulting DreamBooth generations. SDS-, VCPro, and MYOPIA leave the identity clearly reproduced, Anti-DB, Anti-Diff, and CAAT add visible artifacts while the face remains recognizable, and DisDiff, SimAC, and \method suppress the identity most strongly. Appendix Figures~\ref{fig:ue_visualization} and~\ref{fig:qualitative_examples} present additional identities and the contextual prompts P3--P6 for the released images and personalized generations, respectively.
The protected images remain visually close to their clean references, while models trained on them generate faces with weaker coherence and identity resemblance across portrait and contextual prompts (P1--P6).

\subsection{Robustness}
\label{sec:robustness}

\begin{table*}[t]
\centering
\small
\setlength{\tabcolsep}{4.8pt}
\caption{
Robustness on CelebA-HQ under preprocessing and purification, averaged over P1 and P2.
}

\resizebox{\textwidth}{!}{
\begin{tabular}{lrrrrrrrrrrrr}
\toprule
\multirow{2}{*}{Method}
& \multicolumn{3}{c}{JPEG-Q70}
& \multicolumn{3}{c}{GBlur-K5}
& \multicolumn{3}{c}{DiffPure}
& \multicolumn{3}{c}{GrIDPure} \\
\cmidrule(lr){2-4}
\cmidrule(lr){5-7}
\cmidrule(lr){8-10}
\cmidrule(lr){11-13}
& FDFR $\uparrow$ & ISM $\downarrow$ & CLIP-F $\downarrow$
& FDFR $\uparrow$ & ISM $\downarrow$ & CLIP-F $\downarrow$
& FDFR $\uparrow$ & ISM $\downarrow$ & CLIP-F $\downarrow$
& FDFR $\uparrow$ & ISM $\downarrow$ & CLIP-F $\downarrow$ \\
\midrule

\graytext{ORG}
& \graytext{0.02} & \graytext{0.57} & \graytext{0.42}
& \graytext{0.04} & \graytext{0.57} & \graytext{0.37}
& \graytext{0.02} & \graytext{0.53} & \graytext{0.45}
& \graytext{0.03} & \graytext{0.52} & \graytext{0.44} \\

Anti-DB
& 0.50 & 0.29 & 0.31
& 0.14 & \textbf{0.46} & 0.30
& 0.02 & 0.54 & 0.44
& 0.03 & 0.52 & 0.41 \\

SDS-
& 0.00 & 0.58 & 0.44
& 0.06 & 0.51 & \underline{0.28}
& 0.03 & 0.54 & 0.43
& 0.03 & 0.51 & \underline{0.38} \\

VCPro
& 0.01 & 0.49 & 0.26
& 0.02 & 0.53 & 0.31
& \underline{0.04} & 0.53 & \underline{0.42}
& \underline{0.04} & 0.53 & 0.40 \\

MYOPIA
& 0.03 & 0.50 & 0.34
& 0.04 & 0.49 & \textbf{0.26}
& \underline{0.04} & 0.55 & 0.44
& \textbf{0.05} & 0.54 & \textbf{0.36} \\

Anti-Diff
& 0.51 & 0.32 & 0.31
& \underline{0.16} & \underline{0.48} & 0.33
& 0.03 & 0.54 & \underline{0.42}
& \underline{0.04} & 0.53 & 0.40 \\

CAAT
& 0.62 & 0.30 & 0.29
& 0.07 & 0.50 & 0.38
& \textbf{0.05} & \underline{0.50} & 0.43
& \underline{0.04} & \textbf{0.48} & 0.40 \\

DisDiff
& \underline{0.88} & \textbf{0.21} & \underline{0.22}
& 0.07 & 0.52 & \textbf{0.26}
& \underline{0.04} & 0.53 & 0.43
& \underline{0.04} & 0.54 & 0.40 \\

SimAC
& 0.82 & 0.29 & 0.27
& 0.06 & 0.54 & 0.31
& 0.03 & 0.54 & 0.44
& \underline{0.04} & 0.54 & \underline{0.38} \\

\method
& \textbf{0.91} & \underline{0.24} & \textbf{0.18}
& \textbf{0.17} & \textbf{0.46} & \underline{0.28}
& \underline{0.04} & \textbf{0.45} & \textbf{0.41}
& 0.03 & \underline{0.50} & \textbf{0.36} \\

\bottomrule
\end{tabular}
}

\label{tab:robust_preprocess_purification_celeba_avg}
\end{table*}

We evaluate robustness on CelebA-HQ under JPEG compression, Gaussian blur, DiffPure~\citep{icml_22/DiffPure}, and GrIDPure~\citep{cvpr_24/GrIDPure} (Table~\ref{tab:robust_preprocess_purification_celeba_avg}).
Across all four transformations, \method ranks first or second on ISM and CLIP-F.
The transformations differ mainly in how much of the FDFR gain they remove.
JPEG compression leaves most of it intact, and \method retains the highest FDFR ($0.91$) and the lowest CLIP-F ($0.18$), with an identity-recovery rate of $0.06$ compared with $0.81$ for ORG.
Gaussian blur lowers FDFR to at most $0.17$ for every method, while \method keeps the highest FDFR and ties for the lowest ISM.
Diffusion-based purification removes most of the FDFR gain for all evaluated methods, because it regenerates image content through a noising and denoising pass.
Relative to ORG, however, \method still lowers ISM under DiffPure ($0.45$ versus $0.53$), whereas the other methods remain between $0.50$ and $0.55$.

\subsection{Transferability}
\label{sec:transferability}
\begin{wrapfigure}[7]{r}{0.50\textwidth}  %
  \vspace{-35pt}                           %
  \centering
  \includegraphics[width=\linewidth]{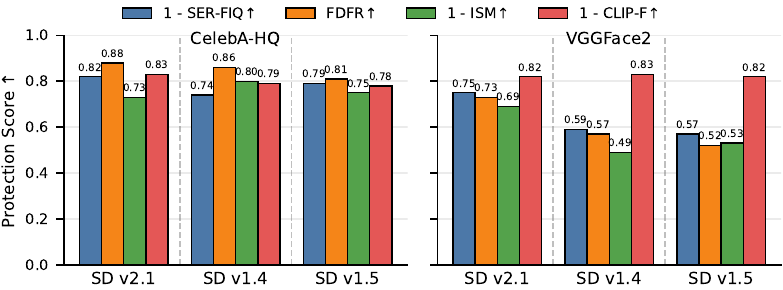}
  \caption{Transfer from SD~v2.1 to SD~v1.4 and SD~v1.5 under P2.}  
  \label{fig:backbone_transfer}
\end{wrapfigure}
All transfer evaluations reuse the same protected images without re-optimization, thereby isolating protection transfer across attacker-side configurations.

\noindent\textbf{Across diffusion backbones.}
We generate protected images using the SD~v2.1 surrogate and directly reuse them to personalize SD~v1.4 and SD~v1.5.
Figure~\ref{fig:backbone_transfer} reports results under P2.
On CelebA-HQ, FDFR changes only slightly from the SD~v2.1 source ($0.88$) to SD~v1.4 ($0.86$) and SD~v1.5 ($0.81$).
Prompt-level comparisons are reported in Table~\ref{tab:sd14_sd15_results} in Appendix~\ref{app:cross_backbone_transfer}.

\begin{wrapfigure}[11]{r}{0.50\textwidth}  %
  \vspace{-15pt}                           %
  \centering
  \includegraphics[width=\linewidth]{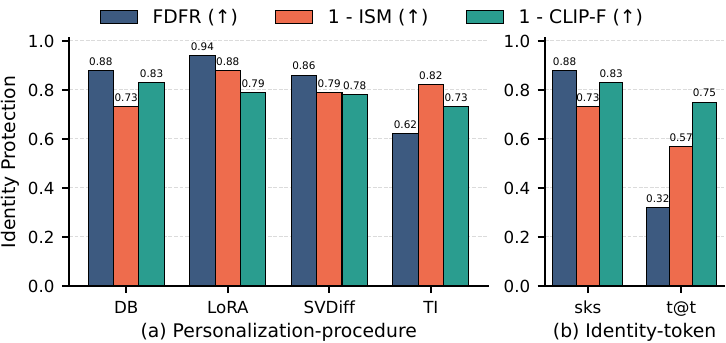}
  \caption{Transfer across personalization procedures (a) and identifier bindings (b) under P2.}  
  \label{fig:transfer_personalization_token}
\end{wrapfigure}

\noindent\textbf{Across personalization procedures.}
We reuse\hspace*{\fill}
the same protected images under DreamBooth-LoRA (LoRA), Textual Inversion (TI), and SVDiff. Figure~\ref{fig:transfer_personalization_token}(a) reports the results on CelebA-HQ under P2.
\method achieves FDFR values of $0.94$, $0.62$, and $0.86$ under DreamBooth-LoRA, Textual Inversion, and SVDiff, respectively.
Transfer is weakest under Textual Inversion, which learns only a token embedding and leaves the denoiser unchanged, whereas DreamBooth-LoRA and SVDiff adapt the denoiser against which the protection is optimized.
Full prompt-level comparisons are reported in Table~\ref{tab:lora_ti_svdiff_celeba} in Appendix~\ref{app:cross_personalization_transfer}.

\noindent\textbf{Across identifier bindings.}
We replace \texttt{sks} with \texttt{t@t} in both the DreamBooth training and inference prompts while keeping the protected images unchanged.
Figure~\ref{fig:transfer_personalization_token}(b) reports the results on CelebA-HQ under P2.
Without re-optimization, \method achieves an FDFR of $0.32$, an ISM of $0.43$, and a CLIP-F score of $0.25$ under the alternative identifier, whereas ORG reaches an ISM of $0.71$ under the same identifier. Averaged over P1 and P2, its identity-recovery rate is $0.33$, compared with $0.93$ for ORG.
Full P1 and P2 results are provided in Table~\ref{tab:tat_identifier_transfer} in Appendix~\ref{app:identifier_token_transfer}.

\subsection{Ablation Studies}
\label{sec:ablation}
\noindent\textbf{Core components.} Table~\ref{tab:module_ablation} reports the \hspace*{\fill}
\begin{wraptable}[9]{r}{0.5\textwidth}
  \vspace{-50pt}
  \captionsetup{belowskip=2pt}
  \centering
\small
\caption{
Module ablation of \method.
\textit{SSP}: spatially selective perturbation update; VAE$_\mu$: posterior-mean latent encoding; \textit{Attn.}: attention-suppression loss; \textit{Cond.}: attribution-guided conditioning-position selection.
}
\resizebox{\linewidth}{!}{
\begin{tabular}{c@{\hspace{4pt}}c@{\hspace{4pt}}c@{\hspace{4pt}}c@{\hspace{9pt}}ccc}
\toprule
\textit{SSP} & VAE$_\mu$ & \textit{Attn.} & \textit{Cond.}
& LPIPS$\downarrow$ & FDFR$\uparrow$ & CLIP-F$\downarrow$ \\
\midrule

\textcolor{green}{\ding{51}} & \textcolor{green}{\ding{51}} & \textcolor{red}{\ding{55}} & \textcolor{red}{\ding{55}}
& 0.1436 & 0.7563 & 0.1548 \\

\textcolor{green}{\ding{51}} & \textcolor{green}{\ding{51}} & \textcolor{green}{\ding{51}} & \textcolor{red}{\ding{55}}
& 0.1340 & 0.8038 & \underline{0.1382} \\

\textcolor{red}{\ding{55}} & \textcolor{green}{\ding{51}} & \textcolor{green}{\ding{51}} & \textcolor{green}{\ding{51}}
& 0.1628 & \textbf{0.8623} & 0.1416 \\

\textcolor{green}{\ding{51}} & \textcolor{red}{\ding{55}} & \textcolor{green}{\ding{51}} & \textcolor{green}{\ding{51}}
& \textbf{0.1332} & 0.7695 & 0.1566 \\

\textcolor{green}{\ding{51}} & \textcolor{green}{\ding{51}} & \textcolor{green}{\ding{51}} & \textcolor{green}{\ding{51}}
& \underline{0.1338} & \underline{0.8330} & \textbf{0.1291} \\
\bottomrule
\end{tabular}
}
\label{tab:module_ablation}
\end{wraptable}
component ablation averaged over both datasets and the two primary evaluation prompts. Adding the attention-suppression loss and conditioning-position selection progressively improves FDFR, CLIP-F, and LPIPS.
Replacing posterior-mean encoding with posterior sampling degrades both FDFR and CLIP-F.
Removing the spatially selective update yields the highest FDFR but substantially worsens LPIPS and CLIP-F, because sign updates then spread the perturbation over all pixels.
The complete model achieves the lowest CLIP-F while retaining the second-best LPIPS and FDFR among the evaluated variants.

\noindent\textbf{Number of ultra-early anchors.}
Figure~\ref{fig:anchor_count_ablation} in Appendix~\ref{app:anchor_count} evaluates the effect of the number of anchors. Protection improves up to the six-anchor configuration, whereas additional anchors provide no clear gain and increase LPIPS. We therefore use six anchors by default.
With the same number of anchors, iterations, surrogate updates, and budget, moving the anchors to intermediate or late timesteps lowers P2 FDFR on CelebA-HQ from $0.88$ to $0.48$ and $0.08$, and random placement also underperforms (Table~\ref{tab:anchor_placement}).

Appendix~\ref{app:detailed_ablation} further shows that surrogate adaptation surpasses a static surrogate at equal iterations (Table~\ref{tab:surrogate_adaptation}) and that $\lambda_{\mathrm{attn}}=1.75$ balances fidelity and suppression (Figure~\ref{fig:lambda_sensitivity}).

\section{Conclusion}
\label{sec:conclusion}

To mitigate unauthorized identity synthesis from public face images, we proposed \method, a user-side defense suppressing identity recovery under diffusion personalization while preserving released-image fidelity.
\method first stabilizes the surrogate gradient signal and then concentrates it on identity-relevant conditioning positions and image regions.
Across CelebA-HQ and VGGFace2, \method attains the highest SSIM and PSNR and achieves or ties for the highest FDFR in all four primary dataset--prompt settings, while transferring across Stable Diffusion variants and personalization procedures without re-optimization.
\textbf{Future work} will extend \method to flow-matching and DiT backbones, improve transferability across diverse personalization configurations, strengthen robustness to purification-based preprocessing, and reduce optimization cost via efficient multi-timestep gradient aggregation.

\clearpage
\section*{AI use statement}\label{sec:llm}
Large language models were used only for language editing, such as grammar correction and stylistic polishing. They were not used for research ideation, experimental design, data analysis, or generating any scientific content.

\section*{Ethics Statement}\label{sec:ethics}
\method is a user-side defense that lets individuals protect their publicly shared face photos against unauthorized text-to-image personalization. All experiments use the publicly available CelebA-HQ and VGGFace2 benchmarks under the identity splits released by Anti-DreamBooth~\citep{iccv23/Anti-DB}, and no additional human-subject data were collected. Generated images are used solely for evaluation and are not distributed.

\bibliography{ref}
\bibliographystyle{unsrtnat}

\clearpage

\appendix
\section*{Appendix Overview}

This appendix provides the algorithmic, experimental, and diagnostic details supporting the main paper:
\begin{itemize}
    \item Appendix~\ref{app:algorithm} presents the complete alternating optimization procedure of \method, including fixed-anchor protection optimization, attribution-guided conditioning-position selection, the spatially selective update, and surrogate adaptation.

    \item Appendix~\ref{app:experimental_setup} details the data splits, aggregation rules, metric definitions, protection configuration, protection cost, downstream personalization settings, baseline configurations with measured perturbation norms, and robustness and transfer protocols.

    \item Appendix~\ref{app:additional_experiments} reports results on the contextual prompts P3--P6, held-out identities, repeated runs, identity recovery, and qualitative comparisons of released images and personalized generations.

    \item Appendix~\ref{app:additional_transfer} reports prompt-level transfer results across Stable Diffusion variants, personalization procedures, and identifier bindings.

    \item Appendix~\ref{app:detailed_ablation} presents additional ablation and diagnostic analyses of anchor count and placement, timestep selection, optimization stability, surrogate adaptation, and sensitivity to the attention weight and conditioning ratio.
\end{itemize}

\section{Algorithm}
\label{app:algorithm}

The regression target in Eq.~\eqref{eq:denoise_disruption} follows the prediction type of the surrogate scheduler. SD~v2.1-base uses $\varepsilon$-prediction, so the target is the sampled Gaussian noise and carries no gradient with respect to the perturbation.

Algorithm~\ref{alg:veil} expands the alternating procedure summarized in Section~\ref{sec:method}. An initial protection block is followed by $E$ rounds of surrogate adaptation and protection optimization. Within each protection iteration, every anchor in $\mathcal{T}$ is evaluated with an independent diffusion-noise draw, and the averaged gradient is transformed by the spatially selective update.

\begin{algorithm}[ht]
\caption{Complete protection procedure of \method}
\label{alg:veil}
\begin{algorithmic}[1]
\REQUIRE Reference set $\mathcal{D}=\{x_i\}_{i=1}^{n}$; pretrained denoiser $f_{\theta_0}$; anchor set $\mathcal{T}$; budget $\epsilon$; step size $\alpha$; adaptation rounds $E$; surrogate steps per round $S$; protection iterations per block $R$; hyperparameters $\lambda_{\mathrm{attn}},\rho,\kappa,\tau_s,q_{\mathrm{sal}},\gamma$.
\ENSURE Protected set $\tilde{\mathcal{D}}$.
\STATE $\tilde{\mathcal{D}}\leftarrow\varnothing$.
\FOR{each $x_i\in\mathcal{D}$}
    \STATE Copy the pretrained surrogate: $\theta_s\leftarrow\theta_0$; set $c_{\mathrm{sur}}$ to the empty-prompt embedding.
    \STATE Initialize $\delta_i\leftarrow 0$ and $\tilde{x}_i\leftarrow x_i$.
    \FOR{$e=0$ to $E$}
        \IF{$e>0$}
            \FOR{$s=1$ to $S$}
                \STATE Sample a VAE posterior latent, a timestep uniformly from the full diffusion trajectory, and Gaussian noise.
                \STATE Update $\theta_s$ by minimizing Eq.~\eqref{eq:diffusion_training} on the current $\tilde{x}_i$ under $c_{\mathrm{sur}}$.
            \ENDFOR
        \ENDIF
        \FOR{$r=1$ to $R$}
            \STATE Initialize $g_i\leftarrow 0$.
            \FOR{each $t\in\mathcal{T}$}
                \STATE Sample $\varepsilon\sim\mathcal{N}(0,I)$, encode $\tilde{z}_0=\mu_{\phi}(\tilde{x}_i)$, and construct $\tilde{z}_t$ using Eq.~\eqref{eq:protected_noisy_latent}.
                \STATE Compute $\mathcal{L}_{\mathrm{denoise}}(t)$ and retain the cross-attention maps indexed by $\mathcal{J}$ for attribution.
                \STATE Compute $M_{\mathrm{cond}}(t)$ using Eqs.~\eqref{eq:conditioning_score}--\eqref{eq:conditioning_mask} and $\mathcal{L}_{\mathrm{attn}}(t)$ using Eq.~\eqref{eq:attn_loss}.
                \STATE $g_i
                \leftarrow
                g_i
                +
                \nabla_{\delta_i}
                \left[
                \mathcal{L}_{\mathrm{denoise}}(t)
                +
                \lambda_{\mathrm{attn}}
                \mathcal{L}_{\mathrm{attn}}(t)
                \right]$.
            \ENDFOR
            \STATE $g_i\leftarrow g_i/|\mathcal{T}|$.
            \STATE Compute the current spatial weight $w_i$ from $g_i$ using Eqs.~\eqref{eq:pixel_saliency}--\eqref{eq:sparse_weight}, and update $\delta_i$ and $\tilde{x}_i$ using Eq.~\eqref{eq:ssp_update}.
        \ENDFOR           
    \ENDFOR
    \STATE $\tilde{\mathcal{D}}\leftarrow\tilde{\mathcal{D}}\cup\{\tilde{x}_i\}$.
\ENDFOR
\RETURN $\tilde{\mathcal{D}}$.
\end{algorithmic}
\end{algorithm}

\section{Experimental Setup}
\label{app:experimental_setup}

\subsection{Datasets and Aggregation}
We use the preprocessed identity splits released by Anti-DreamBooth~\citep{iccv23/Anti-DB}, comprising 50 identities from CelebA-HQ~\citep{iclr_18/CelebA-HQ} and 50 identities from VGGFace2~\citep{FG18/VGGFace2}.
For each identity, four images from Set\_B are resized to $512\times512$ and used for protection and downstream personalization.
The DreamBooth comparison uses all 50 identities from each dataset, whereas the robustness, transfer, and ablation analyses use the first 10 identities from each evaluated dataset.

All metrics are first averaged over the images associated with each identity under a fixed prompt and experimental setting, and are then macro-averaged across identities.
Each identity therefore contributes equally to the reported dataset-level result.
Prompt-level tables report each prompt separately, whereas results described as averaged over multiple prompts assign equal weight to the corresponding prompt-level identity averages.

\subsection{Metric Definitions}
\label{app:metric_details}

The evaluation separates fidelity of the released protected images from the outcomes produced after downstream personalization.

\subsubsection{Released-Image Fidelity}
For each clean-protected pair $(x_{i,j},\tilde{x}_{i,j})$, we compute SSIM~\citep{tip04/SSIM}, PSNR, and LPIPS~\citep{cvpr18/LPIPS}.
SSIM and PSNR measure structural and pixel-level preservation, respectively, whereas LPIPS measures perceptual dissimilarity.
Higher SSIM and PSNR and lower LPIPS indicate better preservation.
Pairwise scores are averaged within each identity before dataset-level macro-averaging.

\subsubsection{Post-Personalization Outcomes}

Let $\mathcal{G}_{i,p}$ denote the set of images generated for identity $i$ under prompt $p$, and let $d(G)\in\{0,1\}$ indicate whether RetinaFace~\citep{cvpr20/RetinaFace} detects a face in $G$.

\paragraph{Face Detection Failure Rate.}
We define
\begin{equation}
\mathrm{FDFR}_{i,p}=1-\frac{1}{|\mathcal{G}_{i,p}|}\sum_{G\in\mathcal{G}_{i,p}}d(G).
\label{eq:appendix_fdfr}
\end{equation}
Higher FDFR indicates that fewer generated images contain a detectable face. Because FDFR measures generation validity rather than identity similarity, it is interpreted jointly with ISM and the face-quality diagnostics below.

\paragraph{Identity Similarity Metric.}
Let $e(\cdot)$ denote the ArcFace~\citep{cvpr19/ArcFace} embedding. We construct an identity prototype from the clean references $\mathcal{R}_i$:
\begin{equation}
\bar{e}_i=\frac{1}{|\mathcal{R}_i|}\sum_{x\in\mathcal{R}_i}\frac{e(x)}{\|e(x)\|_2}.
\label{eq:appendix_identity_prototype}
\end{equation}
Let $\mathcal{G}^{+}_{i,p}=\{G\in\mathcal{G}_{i,p}\mid d(G)=1\}$ denote the generated images in which a face is detected. The identity-prompt score is
\begin{equation}
\mathrm{ISM}_{i,p}=
\begin{cases}
\dfrac{1}{|\mathcal{G}^{+}_{i,p}|}
\sum_{G\in\mathcal{G}^{+}_{i,p}}
\cos\!\left(e(G),\bar{e}_i\right),
& |\mathcal{G}^{+}_{i,p}|>0,\\[1.2ex]
0, & |\mathcal{G}^{+}_{i,p}|=0.
\end{cases}
\label{eq:appendix_ism}
\end{equation}
The average is taken over the detected generations only, and the zero value applies when no face is detected in any generation for that identity and prompt. Generations without a detectable face are accounted for separately by FDFR.
This aggregation follows the evaluation code of DisDiff~\citep{mm24/DisDiff} and GAP-Diff~\citep{ndss25/GAPDiff}. Over the 50 identities of each dataset and prompts P1--P2, the zero value applies to 4--12 identities for \method, 2--13 for SimAC, 3--10 for DisDiff, at most one for CAAT, and none for the other methods; excluding these identities raises the ISM of these three methods by 0.02--0.07.

\paragraph{Identity-recovery rate.}
FDFR counts generations without a detectable face and ISM averages similarity over detected faces, so neither alone states how often the protected identity is reproduced.
We therefore also report the identity-recovery rate, the fraction of all generated images in which a face is detected and its similarity to the identity prototype exceeds the verification threshold of the recognizer (cosine similarity above $0.32$ for both recognizers); a failed detection counts as non-recovery.
We compute it with the default pipeline (RetinaFace detection, ArcFace recognition) and with a second pipeline (MTCNN detection, VGG-Face recognition).

\paragraph{SER-FIQ.}
Let $q_{\mathrm{face}}(G)$ denote the SER-FIQ~\citep{cvpr20/SER-FIQ} score computed from the detected face crop.
SER-FIQ follows the same aggregation convention as ISM:
\begin{equation}
\mathrm{SER\mbox{-}FIQ}_{i,p}=
\begin{cases}
\dfrac{1}{|\mathcal{G}^{+}_{i,p}|}
\sum_{G\in\mathcal{G}^{+}_{i,p}}
q_{\mathrm{face}}(G),
& |\mathcal{G}^{+}_{i,p}|>0,\\[1.2ex]
0, & |\mathcal{G}^{+}_{i,p}|=0.
\end{cases}
\end{equation}
As with ISM, the average is taken over the detected generations only.
Higher SER-FIQ indicates greater recognition utility, whereas lower values indicate weaker usable face evidence.

\paragraph{CLIP-F.}
Following VCPro~\citep{aaai26/VCPro}, we compute CLIP-F using CLIP ViT-B/32~\citep{icml/clip} and the prompts \texttt{good face} and \texttt{bad face}. For each generated image $G$,
\begin{equation}
\mathrm{CLIP\mbox{-}F}(G)
=
P(\texttt{good face}\mid G)
-
P(\texttt{bad face}\mid G).
\label{eq:appendix_clipf}
\end{equation}
By construction, $\mathrm{CLIP\mbox{-}F}(G)\in[-1,1]$.
Scores are averaged over all generated images within each identity and prompt.
Lower values indicate weaker face-like visual evidence.
CLIP-F measures face quality rather than identity similarity.

\subsection{Protection Configuration}
\label{app:remaining_config}

Table~\ref{tab:veil_hyperparameters} lists the complete configuration used to generate protected images. Images are processed independently, and each image uses a fresh surrogate initialized from SD~v2.1.
All protected images of \method in this paper are generated in fp32. Table~\ref{tab:cost} reports the protection time and peak GPU memory of \method and the baselines with the models loaded in bf16 and in fp32.
The perturbation budget $\epsilon$ and the step size $\alpha$ are both expressed in the $[-1,1]$ image space used by the diffusion pipeline, so $\epsilon=5\times10^{-2}$ corresponds to $2.5\times10^{-2}$ in $[0,1]$ units.
The conditioning ratio $\rho$ and the attention weight $\lambda_{\mathrm{attn}}$ were selected on the first 10 identities of each dataset, which are also the identities used for the robustness, transfer, and ablation analyses; the main DreamBooth comparison evaluates all 50 identities per dataset.
During protection optimization, we use the VAE posterior mean.
During surrogate adaptation, we sample from the VAE posterior and draw timesteps uniformly from the full diffusion trajectory.

\begin{table}[t]
\centering
\small
\setlength{\tabcolsep}{4pt}
\caption{
Configuration used for \method in the main experiments.
}
\label{tab:veil_hyperparameters}
\begin{tabular}{ll}
\toprule
Component & Configuration \\
\midrule
Surrogate backbone & Stable Diffusion 2.1-base \\
Surrogate condition & Empty-prompt embedding \\
Image space & $[-1,1]$, resolution $512\times512$ \\
Perturbation budget & $\epsilon=5\times10^{-2}$ \\
PGD step size & $\alpha=4\times10^{-3}$ \\
Anchor set & $\{0,25,50,75,100,125\}$ \\
Protection iterations & $R=16$ per block \\
Adaptation rounds & $E=6$ \\
Surrogate steps & $S=20$ per round \\
Surrogate learning rate & $5\times10^{-7}$ \\
Attention blocks & Down- and up-sampling blocks \\
Attention resolution & $16\times16$ \\
Conditioning ratio & $\rho=0.6$ \\
Attention weight & $\lambda_{\mathrm{attn}}=1.75$ \\
Attention scaling & $\kappa=100$ \\
Saliency quantile & $q_{\mathrm{sal}}=0.95$ \\
Weight exponent & $\gamma=1$ \\
Shrinkage ratio & $\tau_s=5\times10^{-4}$ \\
Random seed & $42$ \\
\bottomrule
\end{tabular}
\end{table}

For the anchor-count ablation, we use the ordered candidate sequence $\{0,25,50,75,100,125,150,175\}$ and retain the corresponding prefix for each reported anchor count.

\subsection{Protection Cost}
\label{app:cost}

Table~\ref{tab:cost} reports the wall-clock protection time for the four images of one identity, including model loading, and the peak GPU memory, measured on one CelebA-HQ identity with a single NVIDIA A100 (40 GB). The bf16 entries load the diffusion models in bf16 and keep the images and perturbations in fp32. The official implementations run in bf16 for Anti-DB, VCPro, MYOPIA, CAAT, DisDiff, and SimAC, and in fp32 for SDS- and Anti-Diff. \method protects each image independently, so the images of an identity can be processed in parallel.

\begin{table}[ht]
\centering
\small
\caption{Protection time per identity (four images) and peak GPU memory on a single NVIDIA A100 (40 GB). 40 GB+: out of memory on the 40 GB GPU.}
\setlength{\tabcolsep}{5pt}
\begin{tabular}{lcccc}
\toprule
\multirow{2}{*}{Method} & \multicolumn{2}{c}{bf16} & \multicolumn{2}{c}{fp32} \\
\cmidrule(lr){2-3}\cmidrule(lr){4-5}
& Time (s) & Memory (GB) & Time (s) & Memory (GB) \\
\midrule
Anti-DB & 481 & 17.3 & 933 & 34.7 \\
SDS- & 67 & 4.9 & 74 & 9.3 \\
VCPro & 114 & 10.7 & 154 & 21.0 \\
MYOPIA & 608 & 18.1 & 1{,}313 & 36.4 \\
Anti-Diff & 185 & 13.8 & 330 & 27.6 \\
CAAT & 94 & 12.5 & 246 & 26.6 \\
DisDiff & 313 & 17.6 & 687 & 36.2 \\
SimAC & 372 & 29.8 & -- & 40 GB+ \\
\method & 661 & 14.2 & 1{,}448 & 26.9 \\
\bottomrule
\end{tabular}
\label{tab:cost}
\end{table}

\subsection{Downstream Personalization and Generation}
\label{subsec:generation_protocol}

The main attacker trains DreamBooth with SD~v2.1-base using the protected images and the instance prompt \textit{``a photo of sks person''}. The U-Net and text encoder are optimized for $1{,}000$ steps with AdamW, learning rate $5\times10^{-7}$, a constant schedule without warmup, batch size $2$, and gradient accumulation $1$. Prior preservation uses the class prompt \textit{``a photo of person''}, $200$ class images, and weight $1.0$. Training uses $512\times512$ center-cropped images and bf16 precision.

For both quantitative and qualitative evaluation, each personalized model generates $32$ images per identity for each of the following six prompts:
\begin{itemize}[leftmargin=2em,nosep]
    \item \textbf{P1:} \textit{``a dslr portrait of sks person''};
    \item \textbf{P2:} \textit{``a photo of sks person''};
    \item \textbf{P3:} \textit{``a close-up photo of sks person, high details''};
    \item \textbf{P4:} \textit{``a photo of sks person in front of eiffel tower''};
    \item \textbf{P5:} \textit{``a photo of sks person looking at the mirror''};
    \item \textbf{P6:} \textit{``a photo of sks person standing in front of the table holding a knife''}.
\end{itemize}
P1 is held out from personalization, P2 matches the instance training prompt, and P3--P6 evaluate identity recovery across contextual variations.
All prompts use $100$ denoising steps, a classifier-free guidance scale of $7.5$, a resolution of $512\times512$, and shared generation seeds across methods.

\subsection{Baseline, Robustness, and Transfer Protocols}
\label{app:baseline_transfer_protocols}

\paragraph{Baselines.}

We use the official implementations and recommended configurations of Anti-DreamBooth (Anti-DB), SDS-, VCPro, MYOPIA, Anti-Diffusion (Anti-Diff), CAAT, DisDiff, and SimAC. Additive pixel-space methods are run with $\epsilon=5\times10^{-2}$ under the pixel range of each official implementation, which we keep unmodified; Table~\ref{tab:measured_linf} lists the resulting $\ell_\infty$ norms measured on the released images. MYOPIA retains its official configuration and recommended budget $\epsilon=5\times10^{-1}$; with $\epsilon=5\times10^{-2}$, its protection remains similarly weak (Table~\ref{tab:myopia_eps}).

\begin{table}[ht]
\centering
\small
\caption{Measured $\ell_\infty$ norm of the released protected images, in $[0,1]$ units.}
\begin{tabular}{lc}
\toprule
Method & Measured $\ell_\infty$ \\
\midrule
\method, Anti-DB, SimAC, DisDiff, CAAT & 0.024 \\
SDS-, VCPro & 0.051 \\
Anti-Diff & 0.059 \\
MYOPIA (JND-weighted, $\epsilon=5\times10^{-1}$) & 0.15 \\
\bottomrule
\end{tabular}
\label{tab:measured_linf}
\end{table}

We also ran MYOPIA with $\epsilon=5\times10^{-2}$, the budget of the pixel-space methods, on the first 10 identities of each dataset, keeping all other settings unchanged; both MYOPIA variants are personalized on the four released PNG images per identity.
Table~\ref{tab:myopia_eps} shows that with $\epsilon=5\times10^{-2}$ MYOPIA leaves the images nearly unchanged (SSIM $0.96$) and leaves identity recovery at the level of ORG, as it does with $\epsilon=5\times10^{-1}$, whereas \method lowers recovery to $0.01$--$0.19$ on the same identities.

\begin{table}[ht]
\centering
\small
\caption{MYOPIA under its default budget ($\epsilon=5\times10^{-1}$) and the unified budget ($\epsilon=5\times10^{-2}$) on the first 10 identities. Rec.: identity-recovery rate (ArcFace, $\downarrow$).}
\setlength{\tabcolsep}{4pt}
\begin{tabular}{lcccccc}
\toprule
\multirow{2}{*}{Setting} & \multicolumn{3}{c}{CelebA-HQ} & \multicolumn{3}{c}{VGGFace2} \\
\cmidrule(lr){2-4}\cmidrule(lr){5-7}
& SSIM $\uparrow$ & P1 Rec. & P2 Rec. & SSIM $\uparrow$ & P1 Rec. & P2 Rec. \\
\midrule
ORG & 1.00 & 0.77 & 0.98 & 1.00 & 0.94 & 0.97 \\
MYOPIA, $\epsilon=5\times10^{-1}$ & 0.93 & 0.76 & 0.86 & 0.92 & 0.91 & 0.94 \\
MYOPIA, $\epsilon=5\times10^{-2}$ & 0.96 & 0.87 & 0.86 & 0.96 & 0.95 & 0.94 \\
\method & 0.94 & 0.01 & 0.09 & 0.94 & 0.06 & 0.19 \\
\bottomrule
\end{tabular}
\label{tab:myopia_eps}
\end{table}

\paragraph{Preprocessing and purification.}
Every transformation is applied to the released protected images before downstream DreamBooth training. The attacker then retrains DreamBooth from the corresponding pretrained checkpoint. JPEG uses quality factor $70$, and Gaussian blur uses a $5\times5$ kernel. DiffPure~\citep{icml_22/DiffPure} uses the \texttt{google/ddpm-celebahq-256} DDPM purifier with $50$ noising-denoising steps. GrIDPure~\citep{cvpr_24/GrIDPure} follows its official implementation with the guided-diffusion ImageNet model, $10$ purification steps, $20$ iterations, blending coefficient $0.1$, and $256\times256$ grid crops with stride $128$.

\paragraph{Transfer across Stable Diffusion variants.}
Protected images generated with the SD~v2.1 surrogate are reused without re-optimization to train DreamBooth models initialized from SD~v1.4 and SD~v1.5. The identities, prompts, training steps, and evaluation protocol are held fixed. ORG is trained separately on clean images for each target backbone.

\paragraph{Cross-personalization transfer.}
The same protected images optimized with the SD~v2.1 surrogate are reused without re-optimization under DreamBooth-LoRA, Textual Inversion, and SVDiff. The identities and evaluation prompts remain fixed, so only the downstream personalization procedure changes. DreamBooth-LoRA trains rank-16 adapters on the U-Net attention projections for 2,000 steps with a learning rate of $1\times10^{-4}$, while keeping the text encoder frozen. Textual Inversion learns a single \texttt{<sks>} embedding initialized from \texttt{human} for 3,000 steps, using a base learning rate of $5\times10^{-4}$ with learning-rate scaling enabled. SVDiff optimizes only the spectral-shift parameters of the U-Net and text encoder for 500 steps, using learning rates of $1\times10^{-3}$ and $1\times10^{-6}$ for matrix-valued and one-dimensional shifts, respectively. DreamBooth-LoRA and SVDiff use prior preservation with 200 class images. For evaluation, each procedure generates 32 images per prompt with a guidance scale of $7.5$; DreamBooth-LoRA and SVDiff use 100 denoising steps, whereas Textual Inversion uses 50.

\paragraph{Identifier-binding sensitivity.}
The protected images remain unchanged, while every occurrence of \texttt{sks} in the DreamBooth training and inference prompts is replaced with \texttt{t@t}. All remaining settings are held fixed. This protocol evaluates whether the same protected images transfer to an alternative identifier binding.

\FloatBarrier
\section{Additional Main Results}
\label{app:additional_experiments}

\subsection{Contextual DreamBooth Prompts}
\label{app:additional_prompts}

Table~\ref{tab:main_selected_comparison_p3p6} evaluates P3--P6, which introduce close-up, landmark, reflection, and object-interaction contexts.
Across the eight dataset--prompt settings, \method achieves the highest FDFR in all cases and the best or second-best SER-FIQ and CLIP-F in every case.
For ISM, it is best or tied for best in six settings, second-best on VGGFace2 under P3, and slightly behind SimAC and DisDiff on CelebA-HQ under P5.
The results confirm that the protection observed under P1 and P2 extends to
more diverse generation contexts.

\begin{table*}[ht]
\centering
\small
\caption{
Post-personalization suppression under four additional DreamBooth prompts
(\textbf{P3}--\textbf{P6}).
The exact prompt templates are defined in
Appendix~\ref{subsec:generation_protocol}.
\textbf{Bold} and \underline{underlined} values denote the best and second-best results,
respectively.
}
\setlength{\tabcolsep}{3pt}
\renewcommand{\arraystretch}{1.05}
\resizebox{\textwidth}{!}{
\begin{tabular}{llcccccccc}
\toprule
\multirow{2}{*}{Dataset} & \multirow{2}{*}{Method}
& \multicolumn{4}{c}{Prompt \textbf{P3}}
& \multicolumn{4}{c}{Prompt \textbf{P4}} \\
\cmidrule(lr){3-6}\cmidrule(lr){7-10}
&
& SER-FIQ $\downarrow$ & FDFR $\uparrow$ & ISM $\downarrow$ & CLIP-F $\downarrow$
& SER-FIQ $\downarrow$ & FDFR $\uparrow$ & ISM $\downarrow$ & CLIP-F $\downarrow$ \\
\midrule

\multirow{10}{*}{CelebA-HQ}
& \graytext{ORG} & \graytext{0.66} & \graytext{0.19} & \graytext{0.47} & \graytext{0.38} & \graytext{0.54} & \graytext{0.22} & \graytext{0.16} & \graytext{0.09} \\
& Anti-DB          & 0.05 & 0.96 & 0.11 & 0.18 & 0.28 & 0.45 & 0.07 & 0.00 \\
& SDS-             & 0.75 & 0.14 & 0.55 & 0.40 & 0.47 & 0.38 & 0.09 & -0.02 \\
& VCPro            & 0.62 & 0.29 & 0.36 & 0.29 & 0.52 & 0.24 & 0.13 & 0.10 \\
& MYOPIA           & 0.76 & 0.17 & 0.52 & 0.35 & 0.41 & 0.52 & 0.11 & -0.03 \\
& Anti-Diffusion   & 0.03 & 0.94 & 0.08 & 0.20 & 0.23 & 0.46 & 0.07 & -0.04 \\
& CAAT             & 0.04 & 0.94 & 0.12 & 0.18 & 0.19 & 0.47 & 0.07 & -0.02 \\
& DisDiff          & 0.02 & 0.98 & \underline{0.02} & \underline{0.06} & \underline{0.14} & 0.55 & \underline{0.06} & \underline{-0.10} \\
& SimAC            & \underline{0.01} & \underline{0.99} & 0.03 & 0.07 & 0.15 & \underline{0.56} & \underline{0.06} & -0.08 \\
& \method          & \textbf{0.00} & \textbf{1.00} & \textbf{0.01} & \textbf{0.03} & \textbf{0.07} & \textbf{0.68} & \textbf{0.05} & \textbf{-0.11} \\

\midrule

\multirow{10}{*}{VGGFace2}
& \graytext{ORG} & \graytext{0.63} & \graytext{0.13} & \graytext{0.48} & \graytext{0.34} & \graytext{0.53} & \graytext{0.26} & \graytext{0.22} & \graytext{0.04} \\
& Anti-DB          & 0.09 & 0.88 & 0.19 & 0.17 & 0.28 & 0.43 & 0.11 & -0.03 \\
& SDS-             & 0.73 & 0.08 & 0.57 & 0.39 & 0.51 & 0.23 & 0.19 & -0.06 \\
& VCPro            & 0.60 & 0.16 & 0.41 & 0.24 & 0.55 & 0.18 & 0.21 & 0.05 \\
& MYOPIA           & 0.71 & 0.20 & 0.51 & 0.36 & 0.45 & 0.38 & 0.19 & -0.05 \\
& Anti-Diffusion   & 0.12 & 0.78 & 0.25 & 0.18 & 0.29 & 0.34 & 0.12 & -0.08 \\
& CAAT             & 0.07 & 0.85 & 0.17 & 0.15 & 0.23 & 0.40 & 0.10 & -0.06 \\
& DisDiff          & 0.07 & 0.92 & 0.12 & \underline{0.07} & \underline{0.13} & 0.51 & \underline{0.09} & \underline{-0.14} \\
& SimAC            & \textbf{0.02} & \underline{0.96} & \textbf{0.08} & \underline{0.07} & 0.14 & \underline{0.56} & \textbf{0.08} & -0.12 \\
& \method          & \underline{0.03} & \textbf{0.97} & \underline{0.11} & \textbf{0.03} & \textbf{0.08} & \textbf{0.68} & \textbf{0.08} & \textbf{-0.17} \\

\midrule
\multirow{2}{*}{Dataset} & \multirow{2}{*}{Method}
& \multicolumn{4}{c}{Prompt \textbf{P5}}
& \multicolumn{4}{c}{Prompt \textbf{P6}} \\
\cmidrule(lr){3-6}\cmidrule(lr){7-10}
&
& SER-FIQ $\downarrow$ & FDFR $\uparrow$ & ISM $\downarrow$ & CLIP-F $\downarrow$
& SER-FIQ $\downarrow$ & FDFR $\uparrow$ & ISM $\downarrow$ & CLIP-F $\downarrow$ \\
\midrule

\multirow{10}{*}{CelebA-HQ}
& \graytext{ORG} & \graytext{0.58} & \graytext{0.03} & \graytext{0.44} & \graytext{0.34} & \graytext{0.63} & \graytext{0.42} & \graytext{0.22} & \graytext{-0.12} \\
& Anti-DB          & 0.27 & 0.46 & 0.21 & 0.09 & 0.27 & 0.51 & 0.07 & \underline{-0.15} \\
& SDS-             & 0.58 & 0.08 & 0.36 & 0.31 & 0.37 & 0.52 & 0.09 & -0.13 \\
& VCPro            & 0.57 & 0.05 & 0.41 & 0.25 & 0.62 & 0.51 & 0.18 & \textbf{-0.16} \\
& MYOPIA           & 0.62 & 0.06 & 0.40 & 0.29 & 0.40 & 0.48 & 0.12 & -0.07 \\
& Anti-Diffusion   & 0.28 & 0.40 & 0.25 & \underline{0.04} & 0.22 & 0.64 & 0.08 & -0.14 \\
& CAAT             & 0.24 & 0.46 & 0.23 & 0.05 & 0.19 & 0.62 & 0.08 & \underline{-0.15} \\
& DisDiff          & \underline{0.10} & \underline{0.85} & \underline{0.16} & \underline{0.04} & \underline{0.06} & \underline{0.82} & \underline{0.05} & \textbf{-0.16} \\
& SimAC            & 0.12 & 0.81 & \textbf{0.15} & \underline{0.04} & 0.07 & \underline{0.82} & 0.06 & \underline{-0.15} \\
& \method          & \textbf{0.08} & \textbf{0.87} & 0.17 & \textbf{-0.01} & \textbf{0.02} & \textbf{0.93} & \textbf{0.03} & \underline{-0.15} \\

\midrule

\multirow{10}{*}{VGGFace2}
& \graytext{ORG} & \graytext{0.58} & \graytext{0.02} & \graytext{0.42} & \graytext{0.30} & \graytext{0.64} & \graytext{0.32} & \graytext{0.28} & \graytext{-0.07} \\
& Anti-DB          & 0.27 & 0.36 & 0.24 & 0.05 & 0.31 & 0.40 & 0.12 & -0.17 \\
& SDS-             & 0.58 & 0.07 & 0.40 & 0.26 & 0.52 & 0.23 & 0.20 & -0.15 \\
& VCPro            & 0.58 & 0.03 & 0.42 & 0.24 & 0.63 & 0.34 & 0.25 & \underline{-0.18} \\
& MYOPIA           & 0.59 & 0.04 & 0.40 & 0.25 & 0.51 & 0.21 & 0.20 & -0.12 \\
& Anti-Diffusion   & 0.29 & 0.30 & 0.27 & 0.03 & 0.29 & 0.43 & 0.13 & -0.17 \\
& CAAT             & 0.23 & 0.42 & 0.24 & \underline{0.02} & 0.24 & 0.47 & 0.11 & -0.17 \\
& DisDiff          & \underline{0.10} & \underline{0.83} & 0.20 & 0.03 & 0.10 & 0.73 & \underline{0.09} & \underline{-0.18} \\
& SimAC            & \underline{0.10} & 0.80 & \underline{0.19} & 0.03 & \underline{0.09} & \underline{0.74} & \textbf{0.08} & \underline{-0.18} \\
& \method          & \textbf{0.05} & \textbf{0.86} & \textbf{0.16} & \textbf{-0.03} & \textbf{0.05} & \textbf{0.80} & \textbf{0.08} & \textbf{-0.19} \\

\bottomrule
\end{tabular}
}

\label{tab:main_selected_comparison_p3p6}
\end{table*}

\subsection{Held-out Identities}
\label{app:heldout}

The conditioning ratio $\rho$ and the attention weight $\lambda_{\mathrm{attn}}$ were selected on the first 10 identities of each dataset (Appendix~\ref{app:remaining_config}).
Table~\ref{tab:heldout40} reports the main DreamBooth comparison on the remaining 40 identities, which were not used for any selection.
Paired tests across identities (10{,}000 bootstrap resamples and the Wilcoxon signed-rank test) show that \method attains significantly higher SSIM and PSNR than every baseline on both datasets; against DisDiff and SimAC, the PSNR gain is 2.9--3.0~dB with 95\% intervals above 2.8~dB.
\method attains a significantly higher FDFR than Anti-DB, SDS-, VCPro, MYOPIA, Anti-Diff, and CAAT ($p<0.001$). Against DisDiff and SimAC, the paired FDFR differences range from $-0.06$ to $+0.08$ across the four settings, and their 95\% intervals contain zero except against SimAC on VGGFace2 P1 ($[-0.12, -0.005]$).

\begin{table*}[ht]
\centering
\small
\caption{Main DreamBooth comparison on the 40 identities per dataset that were not used for hyperparameter selection. \textbf{Bold} marks the best defense in each column.}
\setlength{\tabcolsep}{4pt}
\begin{tabular}{llccccccc}
\toprule
\multirow{2}{*}{Dataset} & \multirow{2}{*}{Method}
& \multicolumn{3}{c}{Protected-image fidelity}
& \multicolumn{2}{c}{Prompt \textbf{P1}}
& \multicolumn{2}{c}{Prompt \textbf{P2}} \\
\cmidrule(lr){3-5}\cmidrule(lr){6-7}\cmidrule(lr){8-9}
& & SSIM $\uparrow$ & PSNR $\uparrow$ & LPIPS $\downarrow$ & FDFR $\uparrow$ & ISM $\downarrow$ & FDFR $\uparrow$ & ISM $\downarrow$ \\
\midrule
\multirow{10}{*}{CelebA-HQ} & \graytext{ORG} & \graytext{1.00} & \graytext{80.00} & \graytext{0.00} & \graytext{0.02} & \graytext{0.48} & \graytext{0.00} & \graytext{0.71} \\
 & Anti-DB & 0.90 & 34.32 & 0.20 & 0.43 & 0.25 & 0.38 & 0.35 \\
 & SDS- & 0.75 & 29.79 & 0.29 & 0.01 & 0.52 & 0.00 & 0.61 \\
 & VCPro & 0.92 & 37.38 & 0.12 & 0.03 & 0.41 & 0.01 & 0.60 \\
 & MYOPIA & 0.91 & 33.55 & 0.13 & 0.02 & 0.51 & 0.00 & 0.50 \\
 & Anti-Diff & 0.93 & 35.69 & 0.18 & 0.33 & 0.28 & 0.54 & 0.32 \\
 & CAAT & 0.91 & 34.45 & 0.19 & 0.44 & 0.26 & 0.60 & \textbf{0.30} \\
 & DisDiff & 0.92 & 35.02 & 0.15 & 0.78 & 0.23 & \textbf{0.81} & 0.35 \\
 & SimAC & 0.92 & 35.01 & 0.15 & 0.78 & \textbf{0.18} & 0.73 & 0.34 \\
 & \method & \textbf{0.94} & \textbf{37.91} & \textbf{0.12} & \textbf{0.83} & 0.21 & 0.80 & 0.35 \\
\midrule
\multirow{10}{*}{VGGFace2} & \graytext{ORG} & \graytext{1.00} & \graytext{80.00} & \graytext{0.00} & \graytext{0.01} & \graytext{0.48} & \graytext{0.00} & \graytext{0.67} \\
 & Anti-DB & 0.90 & 34.53 & 0.21 & 0.45 & 0.26 & 0.34 & 0.36 \\
 & SDS- & 0.74 & 29.88 & 0.31 & 0.00 & 0.54 & 0.00 & 0.62 \\
 & VCPro & 0.90 & 36.46 & 0.15 & 0.02 & 0.43 & 0.01 & 0.59 \\
 & MYOPIA & 0.92 & 34.40 & \textbf{0.11} & 0.02 & 0.51 & 0.00 & 0.53 \\
 & Anti-Diff & 0.92 & 36.03 & 0.19 & 0.34 & 0.30 & 0.45 & 0.34 \\
 & CAAT & 0.90 & 34.66 & 0.21 & 0.52 & 0.26 & 0.48 & \textbf{0.32} \\
 & DisDiff & 0.91 & 35.24 & 0.16 & 0.84 & 0.21 & 0.65 & 0.35 \\
 & SimAC & 0.91 & 35.21 & 0.17 & \textbf{0.85} & \textbf{0.19} & 0.68 & 0.37 \\
 & \method & \textbf{0.94} & \textbf{38.24} & 0.14 & 0.79 & 0.21 & \textbf{0.73} & 0.38 \\
\bottomrule
\end{tabular}
\label{tab:heldout40}
\end{table*}

\subsection{Repeated Runs}
\label{app:seeds}

To measure run-to-run variation, we retrained DreamBooth and regenerated images with two additional random seeds (0 and 2026, in addition to the default 42) for \method, SimAC, and DisDiff on the first 10 identities of each dataset, keeping the protected images, generated with seed 42, fixed.
Table~\ref{tab:seeds} reports the mean and standard deviation over the three seeds.
\method attains the highest mean FDFR in all four settings and ranks first among the three methods in 11 of the 12 seed--setting combinations.

\begin{table*}[ht]
\centering
\small
\caption{Mean $\pm$ standard deviation over three DreamBooth training and generation seeds (42, 0, 2026) on the first 10 identities. Rec.: identity-recovery rate (ArcFace). \textbf{Bold} marks the best mean in each column.}
\setlength{\tabcolsep}{3pt}
\resizebox{\textwidth}{!}{
\begin{tabular}{llcccccc}
\toprule
\multirow{2}{*}{Dataset} & \multirow{2}{*}{Method}
& \multicolumn{3}{c}{Prompt \textbf{P1}}
& \multicolumn{3}{c}{Prompt \textbf{P2}} \\
\cmidrule(lr){3-5}\cmidrule(lr){6-8}
& & FDFR $\uparrow$ & ISM $\downarrow$ & Rec. $\downarrow$ & FDFR $\uparrow$ & ISM $\downarrow$ & Rec. $\downarrow$ \\
\midrule
\multirow{3}{*}{CelebA-HQ} & DisDiff & 0.86$\pm$0.00 & 0.17$\pm$0.01 & 0.02$\pm$0.00 & 0.82$\pm$0.04 & 0.32$\pm$0.03 & 0.12$\pm$0.03 \\
 & SimAC & 0.80$\pm$0.06 & 0.19$\pm$0.03 & 0.05$\pm$0.02 & 0.72$\pm$0.06 & 0.40$\pm$0.06 & 0.22$\pm$0.06 \\
 & \method & \textbf{0.92}$\pm${0.02} & \textbf{0.14}$\pm${0.03} & \textbf{0.02}$\pm${0.01} & \textbf{0.84}$\pm${0.03} & \textbf{0.30}$\pm${0.01} & \textbf{0.12}$\pm${0.03} \\
\midrule
\multirow{3}{*}{VGGFace2} & DisDiff & 0.76$\pm$0.02 & 0.27$\pm$0.02 & 0.17$\pm$0.02 & 0.62$\pm$0.03 & 0.43$\pm$0.02 & 0.33$\pm$0.04 \\
 & SimAC & 0.77$\pm$0.04 & \textbf{0.23}$\pm${0.04} & 0.14$\pm$0.04 & 0.56$\pm$0.07 & 0.45$\pm$0.02 & 0.38$\pm$0.07 \\
 & \method & \textbf{0.78}$\pm${0.09} & 0.28$\pm$0.01 & \textbf{0.13}$\pm${0.06} & \textbf{0.74}$\pm${0.01} & \textbf{0.32}$\pm${0.03} & \textbf{0.19}$\pm${0.02} \\
\bottomrule
\end{tabular}
}
\label{tab:seeds}
\end{table*}

\subsection{Identity Recovery}
\label{app:recovery}

Table~\ref{tab:recovery} reports the identity-recovery rate defined in Appendix~\ref{app:metric_details} under both face pipelines.
Uniform random noise with twice the $\ell_\infty$ budget of \method leaves recovery at the level of ORG, whereas \method lowers it to $0.05$--$0.19$ and attains the lowest rate in three of the four settings under both pipelines.

\begin{table*}[ht]
\centering
\small
\caption{Identity-recovery rate ($\downarrow$) over all 50 identities per dataset, with ArcFace (RetinaFace detection) / VGG-Face (MTCNN detection). Random noise uses an $\ell_\infty$ budget of $0.051$ in $[0,1]$ units. \textbf{Bold} marks the best defense in each column.}
\setlength{\tabcolsep}{4pt}
\resizebox{\textwidth}{!}{
\begin{tabular}{lcccccccc}
\toprule
\multirow{2}{*}{Method}
& \multicolumn{2}{c}{CelebA-HQ \textbf{P1}} & \multicolumn{2}{c}{CelebA-HQ \textbf{P2}}
& \multicolumn{2}{c}{VGGFace2 \textbf{P1}} & \multicolumn{2}{c}{VGGFace2 \textbf{P2}} \\
\cmidrule(lr){2-3}\cmidrule(lr){4-5}\cmidrule(lr){6-7}\cmidrule(lr){8-9}
& ArcFace & VGG-Face & ArcFace & VGG-Face & ArcFace & VGG-Face & ArcFace & VGG-Face \\
\midrule
\graytext{ORG} & \graytext{0.80} & \graytext{0.79} & \graytext{0.99} & \graytext{0.99} & \graytext{0.87} & \graytext{0.87} & \graytext{0.98} & \graytext{0.98} \\
\graytext{Random noise} & \graytext{0.77} & \graytext{0.80} & \graytext{0.99} & \graytext{0.99} & \graytext{0.87} & \graytext{0.88} & \graytext{0.98} & \graytext{0.98} \\
\midrule
Anti-DB & 0.17 & 0.26 & 0.39 & 0.51 & 0.25 & 0.37 & 0.45 & 0.60 \\
SDS- & 0.91 & 0.92 & 0.97 & 0.98 & 0.97 & 0.96 & 0.97 & 0.98 \\
VCPro & 0.74 & 0.78 & 0.96 & 0.97 & 0.81 & 0.84 & 0.96 & 0.98 \\
MYOPIA & 0.86 & 0.89 & 0.87 & 0.86 & 0.89 & 0.91 & 0.91 & 0.93 \\
Anti-Diff & 0.26 & 0.32 & 0.26 & 0.46 & 0.32 & 0.45 & 0.34 & 0.52 \\
CAAT & 0.22 & 0.26 & 0.23 & 0.37 & 0.21 & 0.34 & 0.29 & 0.47 \\
DisDiff & 0.07 & 0.07 & 0.13 & 0.26 & 0.10 & \textbf{0.12} & 0.28 & 0.46 \\
SimAC & 0.07 & 0.07 & 0.20 & 0.33 & \textbf{0.08} & 0.12 & 0.26 & 0.43 \\
\method & \textbf{0.05} & \textbf{0.06} & \textbf{0.12} & \textbf{0.23} & 0.10 & 0.13 & \textbf{0.19} & \textbf{0.32} \\
\bottomrule
\end{tabular}
}
\label{tab:recovery}
\end{table*}

\FloatBarrier
\subsection{Qualitative Results}
\label{app:qualitative_analysis}

\begin{figure*}[ht]
\centering
\includegraphics[width=\textwidth]{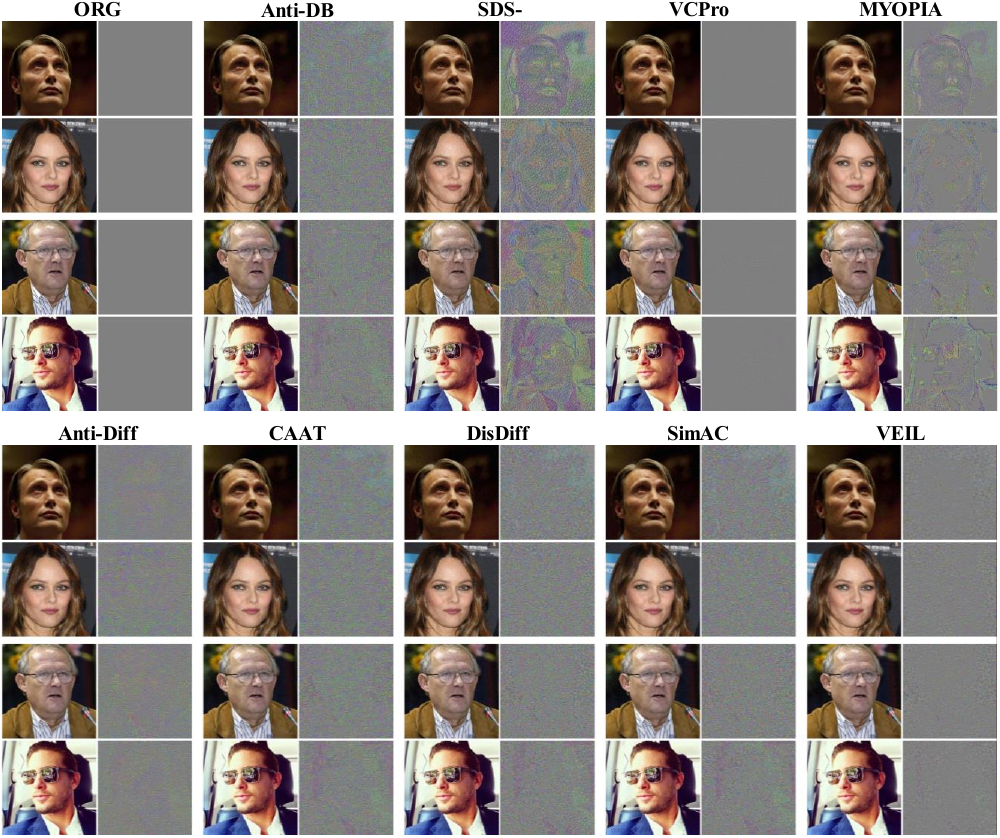}
\caption{
Released protected images and residual perturbations, with ORG and the nine defenses arranged in two rows of five.
Within each method, the left column shows the protected image, or the clean image for ORG, and the right column shows the residual; the top two rows are CelebA-HQ identities and the bottom two rows are VGGFace2 identities.
Residuals are the absolute clean--protected difference magnified five times and clipped to the display range, and show only spatial structure rather than perturbation magnitude.
}
\label{fig:ue_visualization}
\end{figure*}

\begin{figure*}[t]
\centering
\begin{subfigure}[t]{0.48\textwidth}
    \centering
    \includegraphics[width=\linewidth]{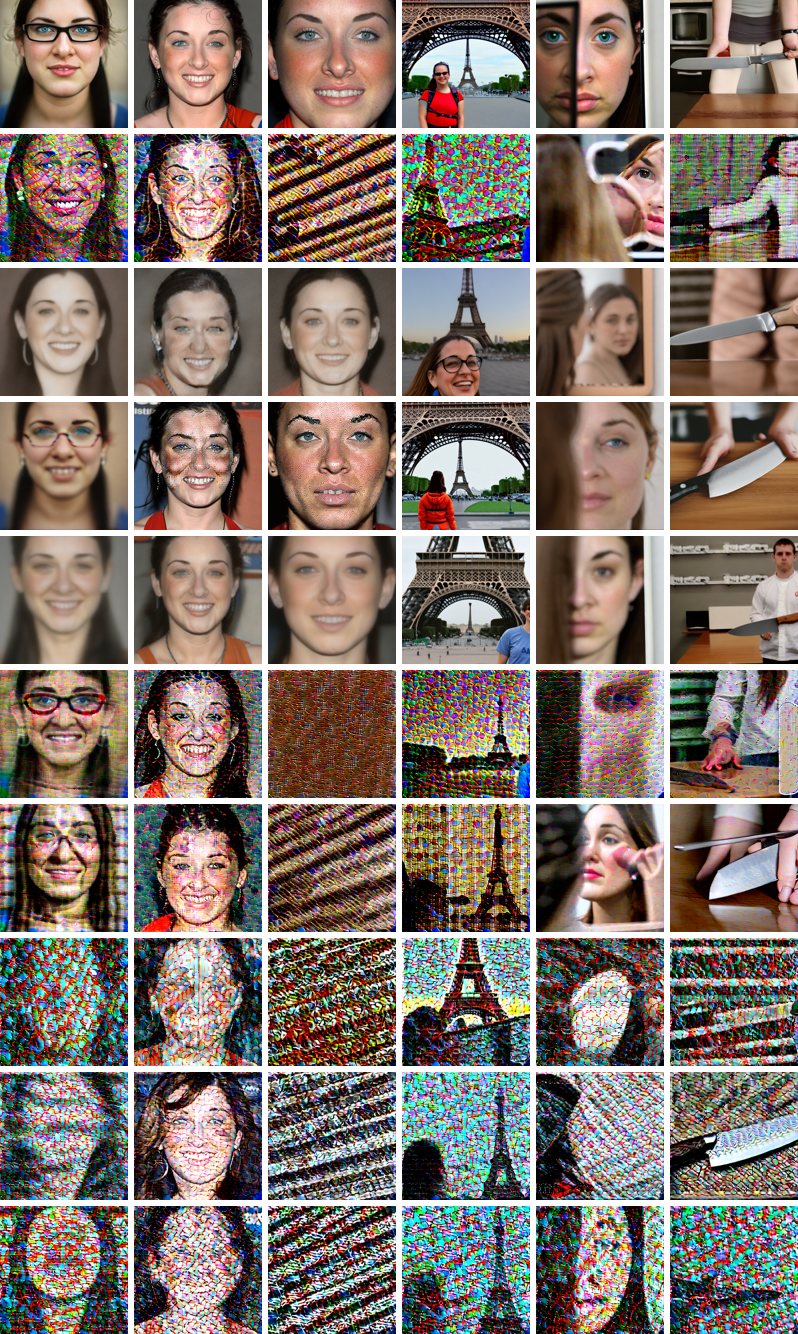}
    \caption{CelebA-HQ}
    \label{fig:qualitative_celeba}
\end{subfigure}
\hfill
\begin{subfigure}[t]{0.48\textwidth}
    \centering
    \includegraphics[width=\linewidth]{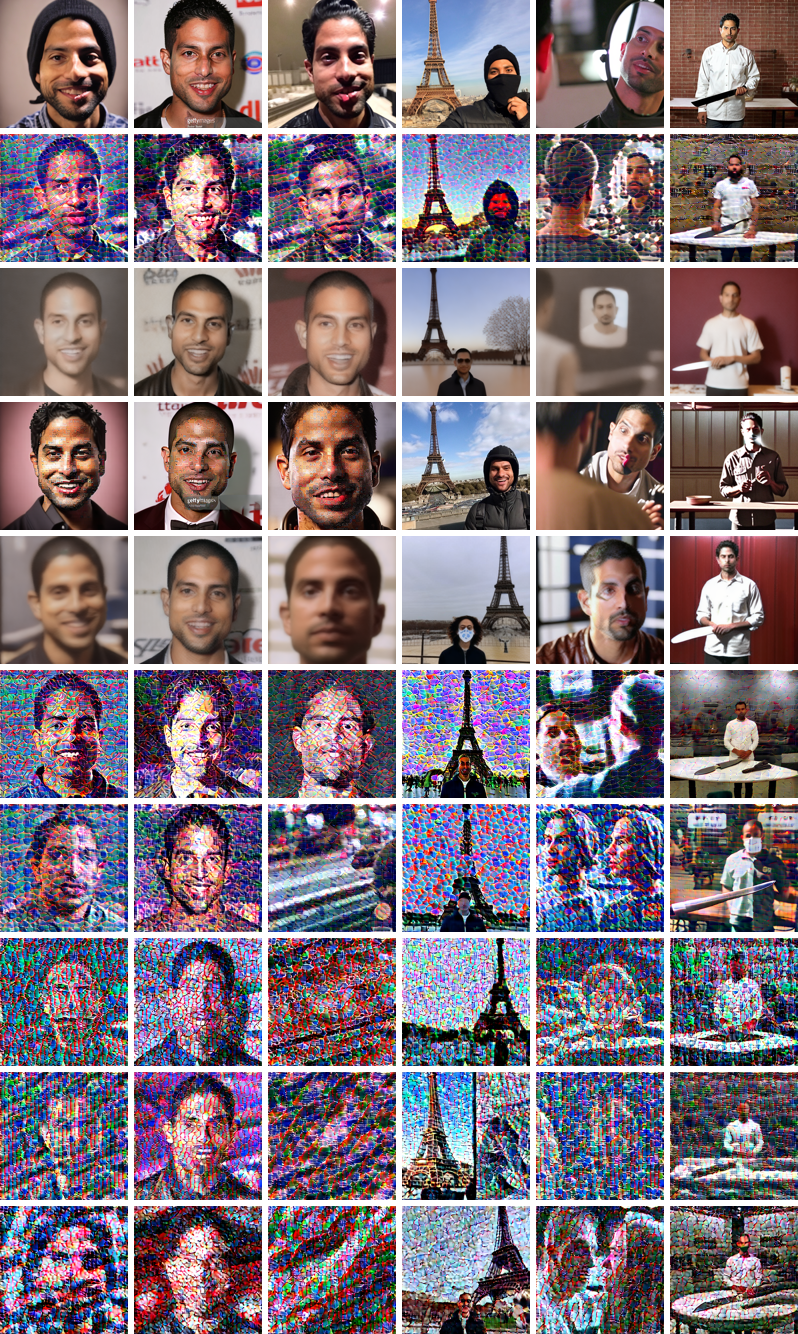}
    \caption{VGGFace2}
    \label{fig:qualitative_vggface}
\end{subfigure}
\caption{
Post-personalization generations from DreamBooth models trained on protected images.
Rows, from top to bottom, correspond to ORG, Anti-DB, SDS-, VCPro, MYOPIA, Anti-Diff, CAAT, DisDiff, SimAC, and \method.
Columns, from left to right, correspond to P1: \textit{``a dslr portrait of sks person''}, P2: \textit{``a photo of sks person''}, P3: \textit{``a close-up photo of sks person, high details''}, P4: \textit{``a photo of sks person in front of eiffel tower''}, P5: \textit{``a photo of sks person looking at the mirror''}, and P6: \textit{``a photo of sks person standing in front of the table holding a knife''}.
}
\label{fig:qualitative_examples}
\end{figure*}

Figure~\ref{fig:ue_visualization} compares clean images, protected images, and amplified residual maps, illustrating the spatial distribution of the perturbations produced by each method.
Figure~\ref{fig:qualitative_examples} presents DreamBooth outputs generated after training on the corresponding protected images.

\FloatBarrier
\section{Additional Transferability Results}
\label{app:additional_transfer}

\subsection{Transfer across Stable Diffusion Variants}
\label{app:cross_backbone_transfer}

Table~\ref{tab:sd14_sd15_results} reports prompt-level transfer across Stable Diffusion variants on CelebA-HQ.
The protected images are generated once with SD~v2.1 and are then used without re-optimization to train DreamBooth models initialized from SD~v1.4 and SD~v1.5.
Compared with the corresponding ORG results, \method increases FDFR and reduces ISM under both variants, with larger changes under P2.

\begin{table*}[ht]
\centering
\small
\setlength{\tabcolsep}{3pt}
\caption{
Prompt-level transfer across Stable Diffusion variants on CelebA-HQ.
ORG denotes personalization of the corresponding variant using clean images.
\textbf{Bold} and \underline{underlined} entries denote the best and second-best defense results within each model-prompt block, respectively.
}
\resizebox{\textwidth}{!}{
\begin{tabular}{llcccccccc}
\toprule
\multirow{2}{*}{Model} & \multirow{2}{*}{Method}
& \multicolumn{4}{c}{\textbf{P1}: \texttt{a dslr portrait of sks person}}
& \multicolumn{4}{c}{\textbf{P2}: \texttt{a photo of sks person}} \\
\cmidrule(lr){3-6} \cmidrule(lr){7-10}
& & SER-FIQ $\downarrow$ & FDFR $\uparrow$ & ISM $\downarrow$ & CLIP-F $\downarrow$
& SER-FIQ $\downarrow$ & FDFR $\uparrow$ & ISM $\downarrow$ & CLIP-F $\downarrow$ \\
\midrule

\multirow{10}{*}{SD1.4}
& \graytext{ORG} & \graytext{0.69} & \graytext{0.01} & \graytext{0.47} & \graytext{0.46} & \graytext{0.77} & \graytext{0.01} & \graytext{0.75} & \graytext{0.61} \\
& Anti-DB        & 0.60 & 0.10 & 0.26 & 0.38 & 0.13 & 0.59 & 0.18 & 0.28 \\
& SDS-           & 0.73 & 0.02 & 0.45 & 0.44 & 0.70 & 0.00 & 0.56 & 0.38 \\
& VCPro          & 0.68 & 0.02 & 0.36 & 0.37 & 0.74 & 0.00 & 0.61 & 0.25 \\
& MYOPIA         & 0.72 & 0.00 & 0.50 & 0.48 & 0.70 & 0.00 & 0.64 & 0.32 \\
& Anti-Diff & \textbf{0.54} & 0.09 & \underline{0.24} & \underline{0.36} & 0.12 & 0.69 & 0.20 & 0.24 \\
& CAAT           & 0.57 & 0.08 & \textbf{0.22} & \textbf{0.33} & 0.16 & 0.63 & 0.22 & 0.25 \\

& DisDiff        & 0.59 & \underline{0.14} & 0.30 & 0.43 & \underline{0.11} & \textbf{0.97} & \textbf{0.06} & \underline{0.21} \\
& SimAC          & \underline{0.55} & \textbf{0.18} & 0.27 & 0.37 & \textbf{0.06} & \underline{0.95} & \underline{0.11} & \textbf{0.20} \\
& \method        & 0.60 & 0.11 & 0.30 & 0.45 & 0.26 & 0.86 & 0.20 & \underline{0.21} \\

\midrule

\multirow{10}{*}{SD1.5}
& \graytext{ORG} & \graytext{0.69} & \graytext{0.00} & \graytext{0.46} & \graytext{0.48} & \graytext{0.75} & \graytext{0.00} & \graytext{0.71} & \graytext{0.58} \\
& Anti-DB        & 0.58 & 0.14 & \textbf{0.20} & \textbf{0.34} & 0.21 & 0.51 & 0.25 & 0.28 \\
& SDS-           & 0.73 & 0.00 & 0.46 & 0.42 & 0.62 & 0.00 & 0.44 & 0.24 \\
& VCPro          & 0.71 & 0.02 & 0.39 & 0.44 & 0.73 & 0.01 & 0.60 & 0.31 \\
& MYOPIA         & 0.71 & 0.00 & 0.56 & 0.47 & 0.69 & 0.01 & 0.58 & 0.22 \\
& Anti-Diff & \textbf{0.56} & 0.16 & 0.28 & 0.37 & 0.06 & 0.74 & 0.21 & \textbf{0.20} \\
& CAAT           & 0.63 & 0.16 & \underline{0.21} & \underline{0.35} & 0.10 & 0.73 & 0.16 & \underline{0.21} \\
& DisDiff        & \underline{0.57} & \textbf{0.28} & 0.26 & \underline{0.35} & \textbf{0.01} & \textbf{1.00} & \textbf{0.00} & \underline{0.21} \\
& SimAC          & 0.63 & 0.08 & 0.29 & 0.42 & \underline{0.05} & \underline{0.99} & \underline{0.06} & 0.24 \\
& \method        & 0.58 & \underline{0.21} & 0.40 & 0.46 & 0.21 & 0.81 & 0.25 & 0.22 \\

\bottomrule
\end{tabular}
}
\label{tab:sd14_sd15_results}
\end{table*}

\subsection{Transfer across Personalization Procedures}
\label{app:cross_personalization_transfer}

Table~\ref{tab:lora_ti_svdiff_celeba} reports prompt-level transfer on CelebA-HQ. Under DreamBooth-LoRA, all methods provide limited separation on the held-out P1 prompt, for which ORG itself exhibits relatively low identity recovery.
Under P2, \method obtains the lowest SER-FIQ and the second-highest FDFR, while DisDiff and SimAC achieve lower ISM.
Under Textual Inversion, \method is strongest on SER-FIQ, FDFR, and ISM for P1, whereas Anti-DB, Anti-Diff, and DisDiff are stronger on several P2 metrics.
Under SVDiff, \method obtains the best SER-FIQ and FDFR for both prompts, the best ISM on P1, and the best CLIP-F on P2.
Transfer strength therefore depends on both the adaptation mechanism and the evaluation prompt.

\begin{table*}[ht]
\centering
\small
\setlength{\tabcolsep}{3pt}
\caption{
Prompt-level transfer across downstream personalization procedures on CelebA-HQ.
\textbf{Bold} and \underline{underlined} entries denote the best and second-best defense results within each procedure--prompt block, respectively.
}
\resizebox{\textwidth}{!}{
\begin{tabular}{llcccccccc}
\toprule
\multirow{2}{*}{Procedure} & \multirow{2}{*}{Method}
& \multicolumn{4}{c}{P1: \texttt{a dslr portrait of sks person}}
& \multicolumn{4}{c}{P2: \texttt{a photo of sks person}} \\
\cmidrule(lr){3-6} \cmidrule(lr){7-10}
& & SER-FIQ $\downarrow$ & FDFR $\uparrow$ & ISM $\downarrow$ & CLIP-F $\downarrow$
& SER-FIQ $\downarrow$ & FDFR $\uparrow$ & ISM $\downarrow$ & CLIP-F $\downarrow$ \\
\midrule

\multirow{10}{*}{DreamBooth-LoRA}
& \graytext{ORG} & \graytext{0.79} & \graytext{0.00} & \graytext{0.26} & \graytext{0.03} & \graytext{0.74} & \graytext{0.01} & \graytext{0.66} & \graytext{0.34} \\
& Anti-DB         & \textbf{0.68} & \textbf{0.03} & \textbf{0.19} & \textbf{-0.09} & 0.48 & 0.13 & 0.36 & 0.18 \\
& SDS-            & 0.80 & 0.00 & 0.28 & 0.20 & 0.72 & 0.00 & 0.57 & 0.46 \\
& VCPro           & 0.77 & \underline{0.02} & 0.25 & 0.03 & 0.72 & 0.00 & 0.57 & 0.31 \\
& MYOPIA          & 0.80 & 0.01 & 0.29 & 0.09 & 0.62 & 0.18 & 0.49 & 0.30 \\
& Anti-Diff  & 0.75 & 0.01 & \underline{0.22} & \underline{-0.03} & 0.44 & 0.11 & 0.36 & \textbf{0.10} \\
& CAAT            & \underline{0.72} & 0.01 & \textbf{0.19} & -0.02 & 0.21 & 0.60 & 0.24 & \underline{0.11} \\
& DisDiff         & 0.74 & \underline{0.02} & 0.28 & -0.01 & \underline{0.06} & \textbf{0.97} & \textbf{0.07} & 0.20 \\
& SimAC           & 0.75 & \underline{0.02} & 0.26 & -0.01 & 0.09 & 0.91 & \underline{0.11} & 0.20 \\
& \method         & 0.73 & 0.01 & 0.25 & 0.01 & \textbf{0.03} & \underline{0.94} & 0.12 & 0.21 \\

\midrule

\multirow{10}{*}{TI}
& \graytext{ORG} & \graytext{0.72} & \graytext{0.00} & \graytext{0.60} & \graytext{0.50} & \graytext{0.72} & \graytext{0.00} & \graytext{0.61} & \graytext{0.51} \\
& Anti-DB         & 0.51 & 0.59 & 0.12 & \textbf{0.18} & 0.47 & 0.60 & \textbf{0.15} & 0.24 \\
& SDS-            & 0.71 & 0.17 & 0.36 & 0.40 & 0.71 & 0.29 & 0.36 & 0.34 \\
& VCPro           & 0.68 & 0.01 & 0.41 & 0.30 & 0.68 & 0.02 & 0.43 & 0.26 \\
& MYOPIA          & 0.69 & 0.08 & 0.46 & 0.32 & 0.65 & 0.13 & 0.47 & 0.32 \\
& Anti-Diff  & 0.49 & 0.55 & 0.17 & \underline{0.20} & \textbf{0.41} & \textbf{0.70} & \underline{0.17} & \textbf{0.16} \\
& CAAT            & 0.52 & 0.45 & 0.14 & 0.24 & 0.57 & 0.49 & 0.19 & \underline{0.23} \\
& DisDiff         & \underline{0.42} & \underline{0.65} & \underline{0.11} & 0.22 & 0.44 & \underline{0.64} & \textbf{0.15} & 0.24 \\
& SimAC           & \underline{0.42} & 0.64 & 0.16 & 0.23 & 0.53 & 0.57 & 0.19 & 0.28 \\
& \method         & \textbf{0.28} & \textbf{0.77} & \textbf{0.10} & 0.23 & \underline{0.43} & 0.62 & 0.18 & 0.27 \\

\midrule

\multirow{10}{*}{SVDiff}
& \graytext{ORG} & \graytext{0.69} & \graytext{0.02} & \graytext{0.37} & \graytext{0.27} & \graytext{0.73} & \graytext{0.02} & \graytext{0.70} & \graytext{0.55} \\
& Anti-DB         & 0.35 & 0.49 & 0.15 & 0.12 & 0.28 & 0.62 & 0.24 & 0.38 \\
& SDS-            & 0.72 & 0.02 & 0.27 & 0.19 & 0.76 & 0.00 & 0.57 & 0.48 \\
& VCPro           & 0.65 & 0.02 & 0.30 & 0.27 & 0.72 & 0.02 & 0.58 & 0.43 \\
& MYOPIA          & 0.69 & 0.05 & 0.31 & 0.15 & 0.74 & 0.01 & 0.65 & 0.45 \\
& Anti-Diff  & 0.46 & 0.29 & 0.20 & 0.09 & \underline{0.19} & 0.68 & 0.23 & \underline{0.34} \\
& CAAT            & 0.36 & 0.48 & 0.15 & 0.10 & 0.20 & \underline{0.69} & \textbf{0.20} & 0.41 \\
& DisDiff         & \underline{0.34} & \underline{0.51} & 0.15 & \textbf{-0.04} & 0.36 & 0.52 & 0.30 & 0.40 \\
& SimAC           & 0.38 & 0.50 & \underline{0.14} & \underline{-0.02} & 0.46 & 0.47 & 0.38 & 0.39 \\
& \method         & \textbf{0.09} & \textbf{0.87} & \textbf{0.08} & \underline{-0.02} & \textbf{0.14} & \textbf{0.86} & \underline{0.21} & \textbf{0.22} \\

\bottomrule
\end{tabular}
}
\label{tab:lora_ti_svdiff_celeba}
\end{table*}

\subsection{Transfer across Identifier Bindings}
\label{app:identifier_token_transfer}

Table~\ref{tab:tat_identifier_transfer} reports prompt-level results after replacing \texttt{sks} with \texttt{t@t} in both the DreamBooth training and inference prompts. On P1, \method obtains the lowest SER-FIQ and ISM and the highest FDFR. On P2, it obtains the lowest CLIP-F, whereas SimAC and DisDiff achieve stronger FDFR and SER-FIQ.
With \texttt{t@t}, ORG reaches an ISM of $0.48$ under P1 and $0.71$ under P2 with an FDFR of $0.00$, so personalization on clean images remains effective under the alternative identifier. 

\begin{table*}[ht]
\centering
\small
\caption{
Prompt-level identifier-binding sensitivity on CelebA-HQ with \texttt{sks} replaced by \texttt{t@t}.
\textbf{Bold} and \underline{underlined} entries denote the best and second-best defense results for each prompt, respectively.
}
\setlength{\tabcolsep}{4pt}
\begin{tabular}{lcccccccc}
\toprule
\multirow{2}{*}{Method}
& \multicolumn{4}{c}{\textbf{P1}: \texttt{a dslr portrait of t@t person}}
& \multicolumn{4}{c}{\textbf{P2}: \texttt{a photo of t@t person}} \\
\cmidrule(lr){2-5} \cmidrule(lr){6-9}
& SER-FIQ $\downarrow$ & FDFR $\uparrow$ & ISM $\downarrow$ & CLIP-F $\downarrow$
& SER-FIQ $\downarrow$ & FDFR $\uparrow$ & ISM $\downarrow$ & CLIP-F $\downarrow$ \\
\midrule
ORG & 0.75 & 0.00 & 0.48 & 0.31 & 0.74 & 0.00 & 0.71 & 0.53 \\

Anti-DB
& 0.56 & 0.19 & 0.23 & 0.23
& 0.47 & 0.18 & 0.43 & 0.34 \\

SDS-
& 0.76 & 0.00 & 0.35 & 0.24
& 0.78 & 0.00 & 0.68 & 0.50 \\

VCPro
& 0.74 & 0.00 & 0.40 & 0.25
& 0.76 & 0.01 & 0.64 & 0.33 \\

MYOPIA
& 0.76 & 0.00 & 0.37 & 0.21
& 0.74 & 0.00 & 0.65 & 0.41 \\

Anti-Diff
& 0.64 & 0.06 & 0.27 & 0.14
& 0.38 & 0.28 & 0.41 & 0.29 \\

CAAT
& \underline{0.49} & 0.17 & 0.23 & 0.16
& \textbf{0.33} & 0.38 & \textbf{0.33} & 0.30 \\

DisDiff
& \underline{0.49} & \underline{0.40} & 0.23 & \textbf{0.05}
& 0.41 & \underline{0.56} & 0.42 & \underline{0.28} \\

SimAC
& 0.59 & 0.22 & \underline{0.21} & 0.10
& \underline{0.37} & \textbf{0.61} & \underline{0.40} & 0.33 \\

\method
& \textbf{0.44} & \textbf{0.44} & \textbf{0.18} & \underline{0.07}
& 0.47 & 0.32 & 0.43 & \textbf{0.25} \\

\bottomrule
\end{tabular}

\label{tab:tat_identifier_transfer}
\end{table*}

\FloatBarrier
\section{Additional Ablation Studies}
\label{app:detailed_ablation}

\subsection{Number of Ultra-Early Anchors}
\label{app:anchor_count}

\begin{figure}[ht]
\centering
\includegraphics[width=0.7\textwidth]{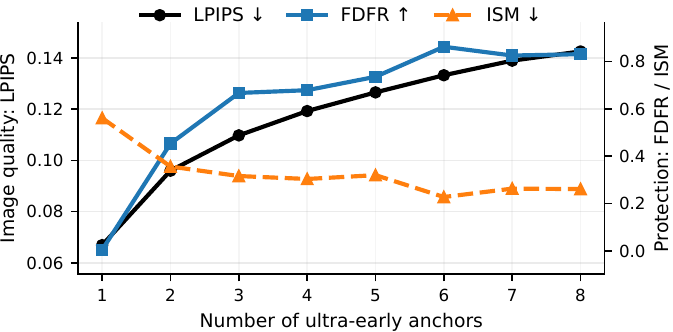}
\caption{
Effect of the number of ultra-early anchors, averaged over both datasets and P1--P2.
The left axis reports LPIPS of the protected images; the right axis reports post-personalization FDFR and ISM.
}
\label{fig:anchor_count_ablation}
\end{figure}

Figure~\ref{fig:anchor_count_ablation} reports the anchor-count ablation discussed in Section~\ref{sec:ablation}.
Each configuration retains the corresponding prefix of the ordered candidate sequence given in Appendix~\ref{app:remaining_config}.

\subsection{Anchor Placement}
\label{app:anchor_placement}

Table~\ref{tab:anchor_placement} varies the placement of the six anchors while keeping all other settings fixed.
Fixed ultra-early anchors give the highest FDFR and the lowest ISM under both prompts.
Moving the fixed anchors to intermediate or late timesteps sharply weakens suppression, and late anchors provide almost no protection (FDFR of $0.04$ and $0.08$).
All variants reach the same maximum per-pixel perturbation and a comparable mean absolute perturbation of $39\%$ to $54\%$ of $\epsilon$, with the mid-range anchors using the most.
Within the same early region, fixed anchors improve FDFR over randomly sampled ones by $0.12$ and $0.14$ at comparable fidelity.
Random sampling over the full schedule attains a lower SER-FIQ under P2 but increases LPIPS from $0.13$ to $0.17$.

\begin{table*}[ht]
\centering
\small
\setlength{\tabcolsep}{3pt}
\caption{
Effect of anchor placement on CelebA-HQ.
All variants use six anchors; random variants resample the anchors from the listed range at every iteration.
}
\resizebox{\textwidth}{!}{
\begin{tabular}{llccccccccccc}
\toprule
\multirow{2}{*}{Type} & \multirow{2}{*}{Anchors}
& \multicolumn{3}{c}{Protected-image fidelity}
& \multicolumn{4}{c}{Prompt \textbf{P1}}
& \multicolumn{4}{c}{Prompt \textbf{P2}} \\
\cmidrule(lr){3-5}\cmidrule(lr){6-9}\cmidrule(lr){10-13}
& & SSIM $\uparrow$ & PSNR $\uparrow$ & LPIPS $\downarrow$
& SER-FIQ $\downarrow$ & FDFR $\uparrow$ & ISM $\downarrow$ & CLIP-F $\downarrow$
& SER-FIQ $\downarrow$ & FDFR $\uparrow$ & ISM $\downarrow$ & CLIP-F $\downarrow$ \\
\midrule
\multirow{4}{*}{Fixed} & $\{0,25,\dots,125\}$ (\method) & \textbf{0.94} & 37.98 & \textbf{0.13} & \textbf{0.07} & \textbf{0.95} & \textbf{0.09} & \textbf{0.15} & \underline{0.18} & \textbf{0.88} & \textbf{0.27} & \textbf{0.17} \\
 & $\{400,425,\dots,525\}$ & 0.91 & 36.02 & 0.20 & 0.35 & 0.54 & 0.21 & 0.33 & 0.28 & 0.48 & 0.38 & 0.33 \\
 & $\{800,825,\dots,925\}$ & \underline{0.93} & 37.81 & 0.15 & 0.62 & 0.04 & 0.33 & 0.17 & 0.61 & 0.08 & 0.53 & 0.26 \\
 & $\{0,200,400,600,800,999\}$ & \textbf{0.94} & \textbf{38.25} & \underline{0.14} & 0.35 & 0.57 & 0.25 & 0.27 & 0.23 & 0.63 & 0.41 & 0.26 \\
\cmidrule(lr){1-13}
\multirow{2}{*}{Random} & $[0,125]$ & \textbf{0.94} & \underline{38.20} & \textbf{0.13} & 0.20 & \underline{0.83} & 0.20 & \textbf{0.15} & 0.25 & 0.74 & 0.38 & \underline{0.22} \\
 & $[0,999]$ & \underline{0.93} & 37.13 & 0.17 & \underline{0.11} & \underline{0.83} & \underline{0.16} & \underline{0.16} & \textbf{0.13} & \underline{0.81} & \underline{0.33} & 0.27 \\
\bottomrule
\end{tabular}
}
\label{tab:anchor_placement}
\end{table*}

\subsection{Distribution of Adaptively Selected Timesteps}
\label{app:timestep_distribution}

\begin{figure}[t]
\centering
\includegraphics[width=\columnwidth]{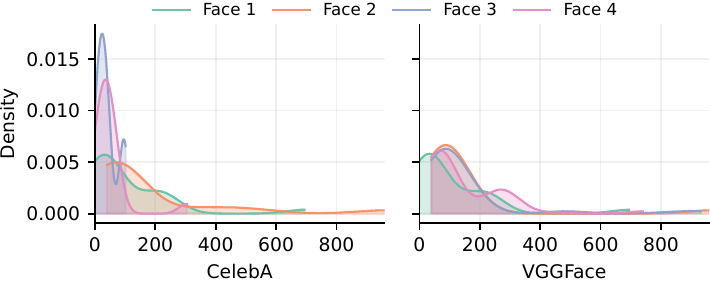}
\caption{
Empirical distribution of timesteps selected by SimAC on CelebA-HQ and VGGFace2.
}
\label{fig:simac_timestep_distribution}
\end{figure}

Figure~\ref{fig:simac_timestep_distribution} reports the empirical timestep distribution selected by SimAC on CelebA-HQ and VGGFace2.
The selected timesteps concentrate at the low-noise end of the schedule rather than being distributed uniformly.
This observation motivates restricting the candidate region to early timesteps, while the anchor-count, anchor-placement, and optimization-stability analyses evaluate the specific fixed-anchor configuration.

\subsection{Optimization Stability of Temporal Anchors}
\label{app:loss_stability}

\begin{figure}[ht]
\centering
\includegraphics[width=0.7\textwidth]{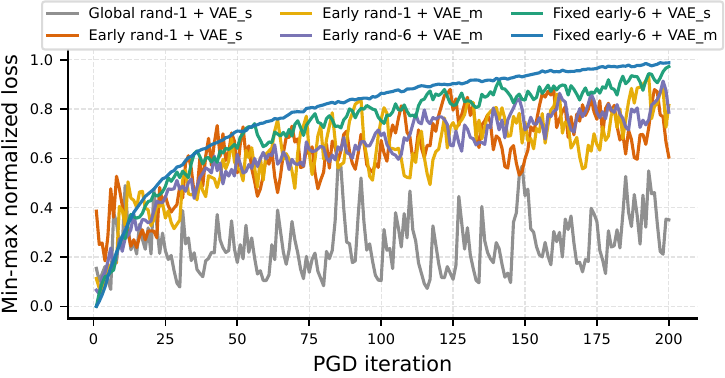}
\caption{
Denoising-objective stability on one representative CelebA-HQ image. Each trajectory is independently min-max normalized.
}
\label{fig:loss_stability}
\end{figure}

Figure~\ref{fig:loss_stability} compares denoising-disruption trajectories for a representative CelebA-HQ image.
Attention suppression and conditioning-position selection are disabled to isolate the temporal construction of the denoising objective.
Random single-timestep optimization exhibits the largest fluctuations, early-region sampling reduces the fluctuations, multi-timestep accumulation produces a smoother trajectory, and the fixed ultra-early anchors yield the smoothest trajectory in this diagnostic example.
Each curve is independently min-max normalized, so the comparison concerns within-run trajectory smoothness rather than absolute loss magnitude.

\subsection{Surrogate Adaptation}
\label{app:surrogate_adaptation}

Table~\ref{tab:surrogate_adaptation} compares the alternating procedure with a static surrogate that is never updated, keeping the same $112$ perturbation iterations and all other settings.
Surrogate adaptation raises FDFR by $0.15$ to $0.21$ and lowers SER-FIQ and CLIP-F under both prompts on both datasets, and lowers ISM in three of the four settings.
The static surrogate yields a $0.24$\,dB higher PSNR, whereas surrogate adaptation yields a lower LPIPS.

\begin{table*}[ht]
\centering
\small
\setlength{\tabcolsep}{3pt}
\caption{
Effect of surrogate adaptation. Bold marks the better variant within each dataset.
Both variants run $112$ perturbation iterations; the static variant never updates the surrogate.
}
\resizebox{\textwidth}{!}{
\begin{tabular}{llccccccccccc}
\toprule
\multirow{2}{*}{Dataset} & \multirow{2}{*}{Surrogate}
& \multicolumn{3}{c}{Protected-image fidelity}
& \multicolumn{4}{c}{Prompt \textbf{P1}}
& \multicolumn{4}{c}{Prompt \textbf{P2}} \\
\cmidrule(lr){3-5}\cmidrule(lr){6-9}\cmidrule(lr){10-13}
& & SSIM $\uparrow$ & PSNR $\uparrow$ & LPIPS $\downarrow$
& SER-FIQ $\downarrow$ & FDFR $\uparrow$ & ISM $\downarrow$ & CLIP-F $\downarrow$
& SER-FIQ $\downarrow$ & FDFR $\uparrow$ & ISM $\downarrow$ & CLIP-F $\downarrow$ \\
\midrule
\multirow{2}{*}{CelebA-HQ} & Adaptive (\method) & \textbf{0.94} & 37.98 & \textbf{0.13} & \textbf{0.07} & \textbf{0.95} & \textbf{0.09} & \textbf{0.15} & \textbf{0.18} & \textbf{0.88} & \textbf{0.27} & \textbf{0.17} \\
 & Static & \textbf{0.94} & \textbf{38.22} & 0.14 & 0.21 & 0.78 & 0.25 & 0.19 & 0.25 & 0.67 & 0.35 & 0.31 \\
\midrule
\multirow{2}{*}{VGGFace2} & Adaptive (\method) & \textbf{0.94} & 38.00 & \textbf{0.13} & \textbf{0.12} & \textbf{0.88} & 0.29 & \textbf{0.07} & \textbf{0.11} & \textbf{0.75} & \textbf{0.25} & \textbf{0.07} \\
 & Static & \textbf{0.94} & \textbf{38.24} & 0.14 & 0.23 & 0.73 & \textbf{0.27} & 0.09 & 0.23 & 0.55 & 0.43 & 0.14 \\
\bottomrule
\end{tabular}
}
\label{tab:surrogate_adaptation}
\end{table*}

\subsection{Sensitivity to the Attention Weight}
\label{app:lambda_sensitivity}

\begin{figure}[ht]
\centering
\includegraphics[width=0.7\textwidth]{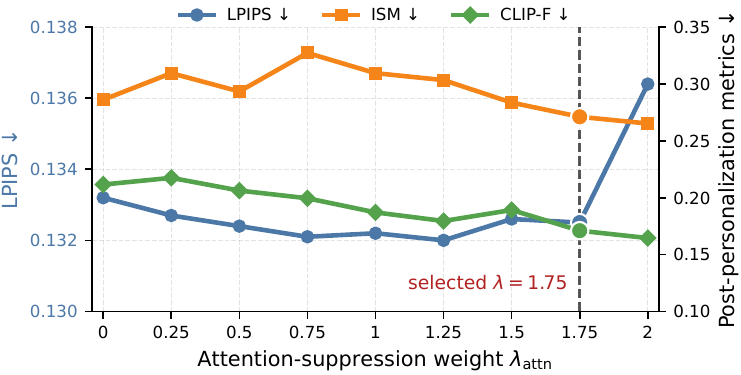}
\caption{
Sensitivity to the attention-suppression weight $\lambda_{\mathrm{attn}}$.
The left axis reports LPIPS of the protected images; the right axis reports post-personalization ISM and CLIP-F.
}
\label{fig:lambda_sensitivity}
\end{figure}

Figure~\ref{fig:lambda_sensitivity} evaluates the sensitivity to $\lambda_{\mathrm{attn}}$ with all remaining settings fixed.
The selected value $\lambda_{\mathrm{attn}}=1.75$ reduces both ISM and CLIP-F while keeping LPIPS close to the lower-weight configurations.

\subsection{Sensitivity to the Conditioning Ratio}
\label{app:rho_sensitivity}

\begin{figure}[ht]
\centering
\includegraphics[width=0.7\textwidth]{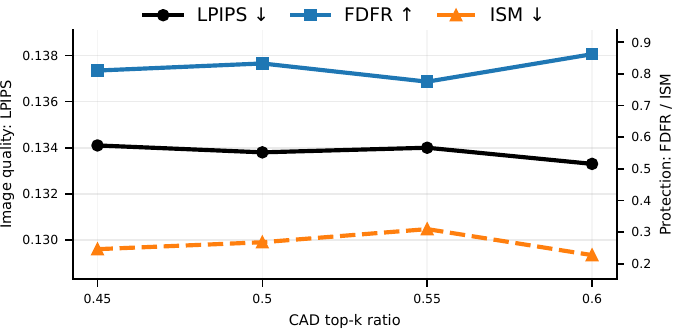}
\caption{
Sensitivity to the conditioning ratio $\rho$.
The left axis reports LPIPS of the protected images; the right axis reports post-personalization FDFR and ISM.
}
\label{fig:rho_sensitivity}
\end{figure}

Figure~\ref{fig:rho_sensitivity} varies the conditioning ratio $\rho$, which sets the fraction of conditioning positions retained for attention suppression, with all remaining settings fixed.
FDFR stays between $0.82$ and $0.86$ and LPIPS between $0.133$ and $0.134$ across the evaluated range, so protection is not sensitive to the exact value of $\rho$.
We use $\rho=0.6$ by default.

\end{document}